\documentclass{article} % For LaTeX2e
\usepackage{iclr2027_conference,times}

\usepackage{amsmath,amsfonts,bm}

\def\eqref#1{equation~\ref{#1}}
\def\1{\bm{1}}

\DeclareMathAlphabet{\mathsfit}{\encodingdefault}{\sfdefault}{m}{sl}
\SetMathAlphabet{\mathsfit}{bold}{\encodingdefault}{\sfdefault}{bx}{n}

\usepackage{hyperref}
\usepackage{url}
\usepackage{array}
\usepackage{graphicx}
\usepackage{booktabs}
\usepackage{multirow}
\usepackage{bbm}
\usepackage{enumitem}
\usepackage{pifont}
\usepackage{wrapfig,lipsum,booktabs}

\newenvironment{appendixtocfont}{\small}{}

\title{Synthesizability-Guided Discrete Diffusion Model for Molecular Generation}

\author{Haokun Zhao, Sharvaree Vadgama, Kunhuan Liu, Andrew Y. Zhou, \\ \bfseries Michael K. Gilson, Rose Yu\thanks{Correspondence to Haokun Zhao \texttt{<haz118@ucsd.edu>}, Rose Yu \texttt{<roseyu@ucsd.edu>}.} \\
University of California, San Diego \\
\texttt{\{haz118, svadgama, anz008, roseyu\}@ucsd.edu} \\
\texttt{\{kul017, mgilson\}@health.ucsd.edu}}

\iclrfinalcopy

\begin{document}

\setcounter{footnote}{1}
\maketitle
\lhead{Synthesizability-Guided Discrete Diffusion Model for Molecular Generation}

\begin{abstract}
% MoML abstract
% Molecular generative models often propose candidates that no synthesis planner can route within a practical compute budget, while the fast heuristics used during generation never certify that a route exists, making synthesizability a challenging task. We define a fixed-budget retrosynthetic-accessibility (RA) label that indicates whether a computer-aided synthesis planning (CASP) tool finds a route to purchasable building blocks within a fixed search budget. We train a noise-conditioned predictor that estimates this label from partially masked SAFE sequences produced during denoising, and use it to guide a discrete diffusion generator without calling the planner or retraining the backbone. We show that adding RA \& docking guidance gives molecules that have improved solve rates and binding affinity scores.

Molecular generative models can propose candidates with favorable predicted properties, but are not guaranteed to generate synthesizable molecules. Candidates that are hard to synthesize cannot readily enter wet-lab experiments. Computer-aided synthesis planning (CASP) tools provide route-specific evidence towards synthesizability, but are too slow to integrate into generation. In this paper, we introduce \textit{SynGuide}, a planner-supervised guidance method for masked discrete diffusion that distills CASP outcomes into a noise-conditioned guidance signal. We define a fixed-budget retrosynthetic-accessibility (RA) label indicating whether a CASP tool finds a route to purchasable building blocks within a fixed search budget. 
We then train a noise-conditioned predictor of the RA-label, and combine its gradient with a docking objective under a normalized multi-objective rule to guide the generation. Under RA-label guidance, the measured planner solve rate increases by $22.4\%$ relative to the unguided backbone. Across three protein targets, combining the two objectives raises the hit rate by $145$--$152\%$ relative to unguided sampling, while either objective alone is worse than the combination. This work provides a practical way to incorporate planner-derived synthesizability objectives into molecular generation without placing expensive retrosynthesis searches in the sampling loop. 
\end{abstract}

\section{Introduction}
\label{sec:Introduction}
% De novo molecular design aims to discover new compounds that satisfy the biological and physicochemical requirements of drug discovery. Generative models can expand the search beyond existing compound libraries, but their practical value depends on whether the proposed molecules can be synthesized and experimentally evaluated. Favorable predicted properties alone are therefore insufficient: a candidate must also admit an accessible synthetic route. This motivates molecular generation methods that account for synthetic accessibility alongside target-specific objectives.

De novo molecular design aims to discover new compounds that satisfy the biological and physicochemical requirements of drug discovery. Recent generative models have demonstrated progress in designing candidate molecules with favorable predicted binding affinity~\citep{eckmann2022limo,eckmann2025mflal,guan2023d,peng2022pocket2mol}, drug-likeness~\citep{you2018graph,jin2018junction,zhou2019optimization,Shi*2020GraphAF:,xie2021mars,bengio2021flow}, selectivity~\citep{liu2021drugex,isigkeit2024automated}, and ADMET properties~\citep{lim2018molecular,kang2019conditional,kyro2025cardiogenai}. However, favorable property predictions do not establish synthetic feasibility. Synthesis depends on the availability of starting materials, applicable reactions, and route-specific factors such as operational complexity and yield. Structure-based heuristics provide inexpensive approximations of synthetic accessibility but do not explicitly establish a route. Computer-aided synthesis planning (CASP) tools offer more direct evidence by searching for candidate routes to available starting materials \citep{genheden2020aizynthfinder,segler2018planning,tu2025askcosopensourcesoftware}, although their computational cost can limit their use within generative optimization.

Recent work has made synthesis more explicit in generation. SynNet optimizes synthesis trees \citep{gao2022synnet}, RxnFlow generates reaction pathways over purchasable building blocks \citep{seo2025generative}, and SynFormer generates within a synthesis-defined chemical space \citep{gao2025generative}. These studies demonstrate the value of synthesis-aware learning, but expose a tradeoff: route-generative methods restrict generation to their reaction actions and building-block catalogues, while complete-structure predictors do not score intermediate molecular states. Planner-in-the-loop optimization retains a molecular generator but repeatedly pays the CASP cost \mbox{\citep{guo2025directly,chen2026design}}. Our goal is to preserve a molecular generator that is not bounded by a reaction-template action space while making a planner-derived signal available throughout sampling.

We address this mismatch with planner-supervised discrete guidance \textit{SynGuide} (Figure \ref{fig:workflow}). We first define a fixed-budget retrosynthetic-accessibility (RA) label indicating whether AiZynthFinder finds a route to available building blocks under a specified planner configuration. This label captures a computational planning outcome rather than an unconditional claim of experimental synthesizability. We then train a noise-conditioned predictor on partially masked Sequential Attachment-based Fragment Embedding (SAFE) sequences \citep{noutahi2024gotta}, using the planner outcome of each associated complete molecule as supervision. Following the predictor-guidance formulation of discrete diffusion, we use this predictor to adjust the denoising transitions of a frozen GenMol backbone. Planner evaluations are performed offline to construct the training labels; guided sampling subsequently uses the learned predictor without further planner calls. Combining this signal with a target-specific docking predictor enables the relative emphasis on accessibility and docking to be adjusted at sampling time.

% \begin{figure}[h]
% \begin{center}
% %\framebox[4.0in]{$\;$}
% \label{}
% \includegraphics[width=\linewidth]{figures/figure_synth_minimal.png}
% \end{center}
% \caption{\textit{SynGuide} guides generation into the synthesizable region. The green shaded area marks molecules with a retrosynthetic route found by CASP tools. Gray is the unguided generation, violet is generation with SynGuide.}
% \label{fig:synth}
% \end{figure}

\begin{wrapfigure}{r}{0.45\textwidth}
  \vspace{-\intextsep}
  \centering
  \includegraphics[width=0.45\textwidth]{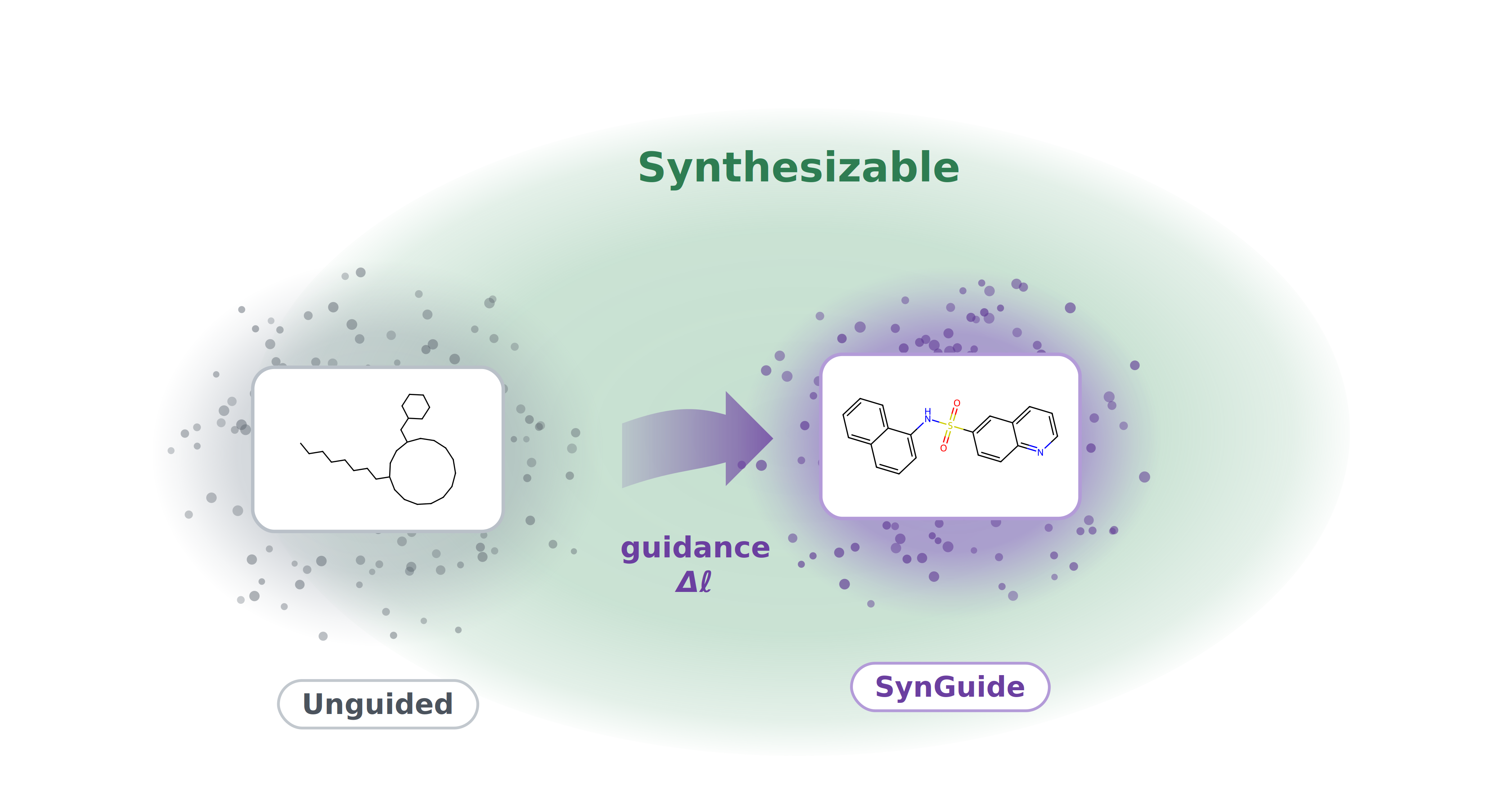}
  \caption{\textit{SynGuide} guides generation into the synthesizable region. The green shaded area marks molecules with a retrosynthetic route found by CASP tools. Gray is the unguided generation, violet is generation with SynGuide.}
  \label{fig:synth}
\end{wrapfigure}

We evaluate both synthesizability-only guidance and its combination with target-specific docking objectives. Synthesizability-only guidance increases the measured AiZynthFinder solve rate by $22.4\%$. Across three protein targets ACAA1, c-MET, and BRD4(2), intermediate objective weights improve both planner solve rates and docking scores relative to unguided sampling. Comparisons with existing de novo design methods assess the performance of the complete approach, while guidance-mechanism comparisons examine how the predictive signal is used during sampling. We further investigate sensitivity to guidance strength, objective weighting, and planner budget, and evaluate generated molecules under an alternative retrosynthesis configuration to assess transfer beyond the labeling planner. Together, these experiments examine the effectiveness, trade-offs, and configuration dependence of planner-supervised generation.

We summarize the contributions of this work as follows:
\begin{itemize}
\setlength{\itemsep}{0pt}
% \item We define a fixed-budget retrosynthetic-accessibility (RA) label using a CASP planner and train a noise-conditioned predictor to estimate this outcome from partially masked molecular sequences.
% \item We guide a frozen masked discrete diffusion model toward retrosynthetic accessibility at sampling time, increasing the measured CASP solve rate by 15.2 percentage points.
% \item Across three protein targets, we show that combining synthesizability and docking guidance improves both planner solve rates and docking scores over unguided sampling at intermediate objective weights, enabling a tunable trade-off between synthesizability and docking score.
\item We formulate a fixed-budget retrosynthetic-accessibility prediction on partially masked molecular sequences and train a noise-conditioned predictor using CASP outcomes as supervision.
\item We introduce \textit{SynGuide}, a guidance mechanism that carries the predictor into the sampling process, enabling planner-supervised generation without planner calls or backbone updates during sampling.
\item We demonstrate a $22.4\%$ improvement in AiZynthFinder solve rate over unguided backbone and show that, across three protein targets, intermediate combinations of retrosynthetic-accessibility and docking guidance improve both objectives over unguided sampling.
\end{itemize}

\section{Related Work}
\label{sec:Related Work}
% Difference with previous work,e.g., SynNet

\paragraph{Discrete diffusion and guidance.}
\label{sec:discrete-diffusion}

Diffusion models are a class of generative models defined by a denoising network that is trained to remove noise from latent variables \citep{sohl2015deep,ho2020denoising}. Absorbing-state discrete diffusion \citep{austin2021structured} uses a mask token to corrupt categorical sequences, and GenMol \citep{lee2025genmol} applies masked discrete diffusion to molecular generation. Its reverse dynamics can be described by continuous-time transition rates \citep{nisonoff2025unlocking} or discrete-time categorical kernels \citep{schiff2025simple}. Predictor guidance biases these transitions toward a desired outcome, with Taylor approximations reducing the cost of evaluating candidate token changes \citep{nisonoff2025unlocking}. Other approaches include derivative-free value-based guidance \citep{NEURIPS2025_899af0d6} and autoguidance, which uses a weaker generative model instead of a property predictor \citep{karras2024guiding}. We study guidance with a fixed GenMol backbone and a predictor trained to estimate retrosynthesis outcomes from partially masked sequences.

\paragraph{Synthesizability in molecular generation.} 
Synthesizability lies as the central objective of de novo drug design. Despite advances in molecular generation, generated candidates remain challenging to synthesize \citep{gao2020synthesizability,papidocha2026elephant}. Existing synthesizability scores differ in their underlying evidence and computational requirements. Structure-based approaches such as SA \citep{ertl2009estimation} and SYBA \citep{vorvsilak2020syba} estimate synthetic accessibility from fragment statistics and structural features without explicitly identifying a synthetic route. Reaction-informed approaches instead learn from recorded chemistry \citep{coley2018scscore,chen2024estimating}, providing estimates informed by reaction data but not necessarily establishing a route to available starting materials. Planner-derived approaches incorporate more explicit retrosynthetic evidence. RAscore \citep{thakkar2021retrosynthetic} trains a classifier to predict the outcomes of a computer-aided synthesis planning (CASP) tool for complete molecules, while \citet{liu2024evaluating} combines retrosynthetic planning with forward reaction prediction. SYNC \citep{liu2026sync} guides a 3D diffusion model with a learned synthesizability classifier under the same posterior-mean approximation we use. The methods differ in their state spaces. In continuous-coordinate 3D diffusion, the intermediate state is a noisy coordinate field that a classifier can read and a gradient can update. In masked discrete diffusion, the intermediate state is a partially masked token sequence, so the predictor's input must be constructed, and guidance can act only on the logits at masked positions (Appendix~\ref{app:priorart}).

\paragraph{Retrosynthesis planning and synthesis-oriented generation.}
Retrosynthesis planners search for routes from a target molecule to available starting materials \citep{segler2018planning}. Their route-found verdicts depend on four design choices: the reaction model, template-based as in AiZynthFinder's USPTO policy \citep{genheden2020aizynthfinder,thakkar2019datasets} or template-free \citep{zhong2022root}; the search procedure, Monte Carlo tree search or the A$^{*}$ variants of Retro$^{*}$ \citep{chen2020retrostar} and MEEA$^{*}$ \citep{zhao2024meea}, which report finding routes in fewer single-step calls; the building-block stock; and, most consequential for interpreting a label, whether proposals pass a reaction-feasibility filter. AiZynthFinder's USPTO filter discards individual reactions that a trained model judges implausible, whereas an unfiltered single-step model accepts the precursors it generates.
ASKCOS \citep{tu2025askcosopensourcesoftware} and SYNTHIA \citep{szymkuc2016computer,grzybowski2018chematica} make different choices along these same four axes, while Syntheseus \citep{maziarz2024re} provides a framework for varying them in a controlled way. A complementary generative approach builds molecules along synthetic pathways: SynNet generates synthesis trees from building blocks \citep{gao2022synnet}, RxnFlow learns a GFlowNet over reaction actions \citep{seo2025generative}, and SynFormer generates molecules within a synthesis-defined chemical space \citep{gao2025generative}. SynLaD \citep{cretu2025synlad} imposes the same constraint inside a latent diffusion model conditioned on 3D pharmacophore profiles, and PrexSyn \citep{luo2025prexsyn} makes the exploration of that space programmable. These methods depend on their specified reactions and building-block stocks. SynGuide instead learns from a planner's fixed-budget outcomes to guide molecular generation. In \S\ref{sec:crossplanner}, we evaluate whether its gains persist under a different planning configuration.

\section{Background}
\label{sec: background}
\subsection{Discrete Diffusion Models}
\label{sec:discrete-models}

A diffusion model generates data by learning to reverse a fixed noising process that gradually maps clean samples to a simple prior. Let $\mathcal{V}$ be a finite vocabulary and L a sequence length. A clean molecule is a token sequence $x_0 \in \mathcal{V}^L$. Masked discrete diffusion \citep{austin2021structured,lee2025genmol} corrupts a clean token sequence $x_0$ toward an absorbing mask prior $\pi$,
\begin{equation}
  q(x_t\mid x_0)
  \;=\;
  \mathrm{Cat}\!\bigl(x_t;\,\alpha_t x_0+(1-\alpha_t)\pi\bigr),
  \label{eq:forward}
\end{equation}
where \(x_t\) is the partially masked state of $x_0$ at noise time \(t\in[0,1]\), and \(\alpha_t\) decreases monotonically in \(t\). A token that is unmasked at time \(t\) remains unmasked for all \(s<t\). \citet{nisonoff2025unlocking} write the reverse process as a continuous-time Markov chain (CTMC) with rates \(R_t\),
\begin{equation}
  p(x_{t+\mathrm{d}t}=\tilde{x}\mid x_t=x)
  \;=\;
  \delta_{x,\tilde{x}}+R_t(x,\tilde{x})\,\mathrm{d}t,
  \label{eq:ctmc}
\end{equation}
so that in continuous time only one token can change at a given instant. Here $R_t(x,\tilde{x})$ is the instantaneous rate from a state \(x\) to a candidate \(\tilde{x}\), and \(\delta_{x,\tilde{x}}\) is the Kronecker delta. \citet{schiff2025simple} write the corresponding discrete-time reverse step as a categorical \(p(x_s\mid x_t)\) induced by the same denoiser.

\subsection{Predictor guidance for Discrete Diffusion}
\label{sec:discrete-guidance}

Predictor guidance reweights the reverse process of diffusion without retraining the generator \citep{nisonoff2025unlocking,schiff2025simple}. In the CTMC formulation, the guided rates are the unguided rates multiplied by time-dependent likelihood ratio,
\begin{equation}
  R_t(x,\tilde{x}\mid y)
  \;=\;
  \frac{p(y\mid\tilde{x},t)}{p(y\mid x,t)}\,R_t(x,\tilde{x}),
  \qquad \tilde{x}\neq x,
  \label{eq:nisonoff}
\end{equation}
where $y$ is the conditioning event or property defined on complete sequences, and \(R_t(x,x\mid y)=-\sum_{\tilde{x}\neq x}R_t(x,\tilde{x}\mid y)\). Guidance
strength \(\gamma\) raises the ratio,
\begin{equation}
  R_t^{(\gamma)}(x,\tilde{x}\mid y)
  \;=\;
  \Biggl[\frac{p(y\mid\tilde{x},t)}{p(y\mid x,t)}\Biggr]^{\gamma}
  R_t(x,\tilde{x}).
  \label{eq:nisonoff-gamma}
\end{equation}
Taylor-approximated guidance (TAG) replaces the log-ratio with a first-order
expansion around a differentiable one-hot state,
\begin{equation}
  \log\frac{p(y\mid\tilde{x},t)}{p(y\mid x,t)}
  \;\approx\;
  (\tilde{x}-x)^{\top}\nabla_x\log p(y\mid x,t),
  \label{eq:tag}
\end{equation}
Hence one backward pass yields a bias for every token.
\citet{schiff2025simple} gives the discrete-time form (D-CBG),
\begin{equation}
  p^{\gamma}(x_s\mid x_t,y)
  \;\propto\;
  p_\phi(y\mid x_s,x_t)^{\gamma}\,p(x_s\mid x_t),
  \label{eq:dcbg}
\end{equation}
and the same first-order expansion of \(\log p_\phi\). Predictor-free guidance (D-CFG), the discrete counterpart of classifier-free guidance (CFG), instead blends a conditional denoiser with an unconditional one. \citet{NEURIPS2025_899af0d6} replaces the gradient with per-step candidate selection under a value function, and \citet{karras2024guiding} extrapolates away from a deliberately degraded copy of the model. All of these mechanisms therefore require a score \(p(y\mid x_t,t)\) at every denoising step. A CASP planner returns a verdict only for a complete molecule \(x_0\), and is undefined on the intermediate state \(x_t\). A noise-conditioned predictor, trained on partially masked sequences, is therefore needed to turn the planner label at \(x_0\) into the score \(p(y\mid x_t,t)\) that these mechanisms require.

\section{Method}
\label{sec:method}

We use a frozen GenMol backbone as our generator. GenMol is a masked discrete diffusion model that generates SAFE sequences \citep{noutahi2024gotta}, with reverse dynamics described by the CTMC formulation in Section~\ref{sec: background} (Equations~\ref{eq:forward}--\ref{eq:ctmc}). The base sampling process does not explicitly optimize retrosynthetic accessibility. We therefore reweight its transitions to favor molecules for which a retrosynthesis planner can identify routes to purchasable building blocks, while keeping the backbone parameters fixed. We define the target property on complete molecules through a binary function $G(x_0)\in\{0,1\}$, which indicates whether the planner finds such a route under a specified configuration and search budget.

\begin{figure}[ht]
\begin{center}
%\framebox[4.0in]{$\;$}
\includegraphics[width=\linewidth]{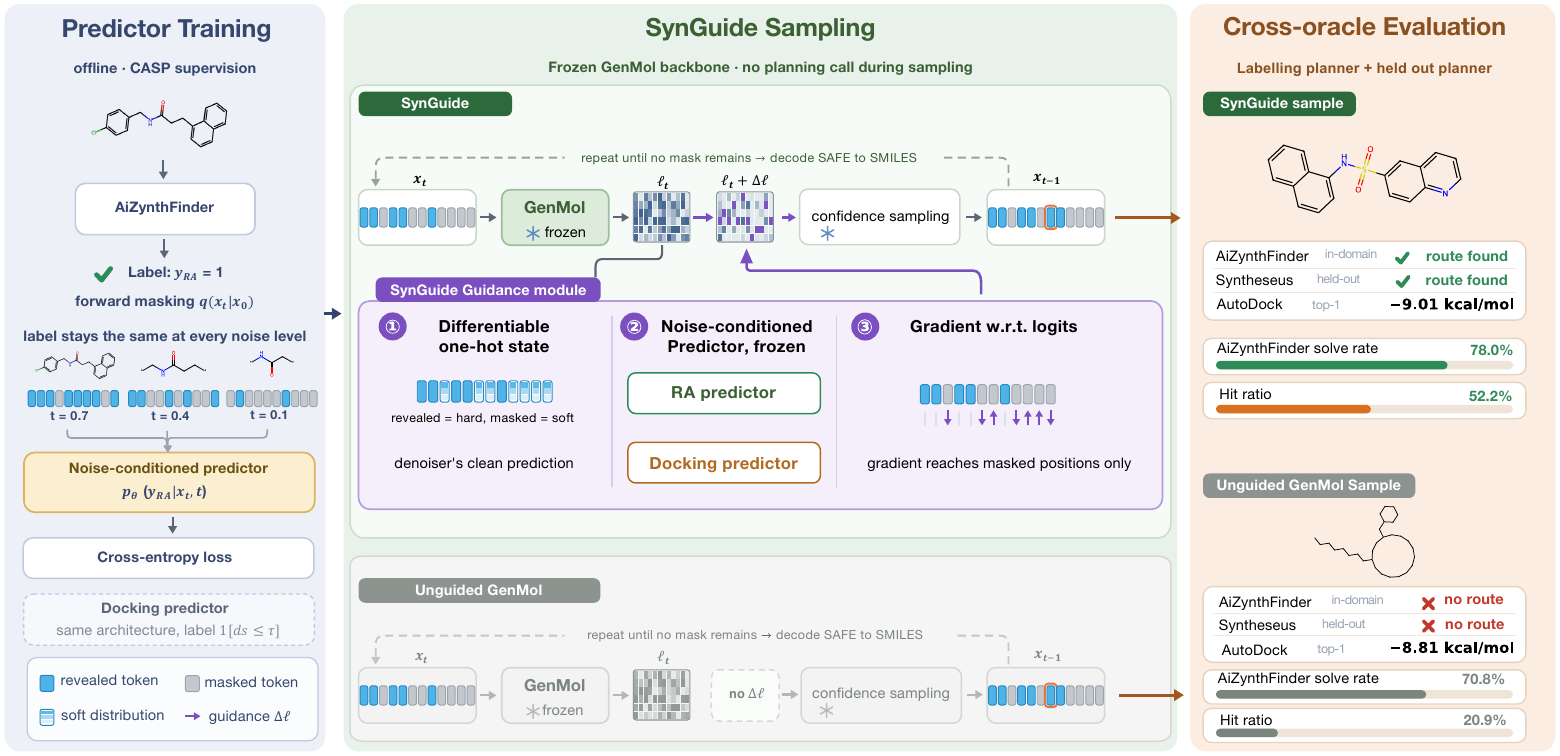}
\end{center}
\vspace{-\intextsep}
\caption{Workflow of \textit{SynGuide}. In the training phase, the predictor is trained on partially masked SAFE sequences. In the sampling phase, the frozen backbone's prediction $\hat{x}_0$ is scored by the predictors at every denoising step, and the weighted gradients are added to the logits at masked positions only. In the evaluation phase, the same molecules are re-scored by the planner that supplied the labels and by a planner held out from training.}
\label{fig:workflow}
\end{figure}

Guidance operates on partially masked states, for which $G$ cannot be directly evaluated. At diffusion time $t$, guidance requires to estimate $p(y_{\mathrm{RA}}=1\mid x_t,t)$: the conditional probability that a complete molecule associated with the current state satisfies the planner criterion. This is the probability required by predictor guidance (Equation~\ref{eq:nisonoff}), which we estimate using a noise-conditioned predictor. Our framework comprises three components: the terminal property $G$, a predictor of its conditional probability on masked states, and an efficient approximation to the resulting transition likelihood ratio. The predictor avoids planner calls during sampling, while the ratio approximation reduces the cost of evaluating candidate transitions. We describe these components in the following three sections. Figure \ref{fig:workflow} illustrates the workflow of the framework.

\textbf{A fixed-budget retrosynthetic-accessibility label}
% \label{sec:ra-label}
Let $\mathcal{A}$ denote a computer-aided synthesis planner and $B$ its search budget. We define a molecule as \emph{solved} if $\mathcal{A}$ identifies a route to purchasable building blocks within $B$, with all other planner settings held fixed. The terminal property is the binary retrosynthetic-accessibility (RA) label:
\begin{equation}
G(x_0)=y_{\mathrm{RA}}(x_0)=
\begin{cases}
1, & \text{if } x_0 \text{ is solved},\\
0, & \text{otherwise}.
\end{cases}
\end{equation}
We use AiZynthFinder with a budget of $B = 500$ Monte Carlo tree search (MCTS) iterations. Appendix~\ref{app:budget} presents the budget sweep supporting this choice and shows that the relative ranking of the evaluated generative distributions remains stable at larger budgets.
% \label{sec:predictor}

\textbf{Noise-conditioned prediction on masked sequences}
 At diffusion time $t$, the sampler operates on a partially masked sequence $x_t$, which cannot be evaluated directly by the retrosynthesis planner. We therefore train a noise-conditioned predictor $p_\phi(y_{\mathrm{RA}}\mid x_t,t)$ to estimate the planner outcome from this intermediate state. Training inputs are obtained by corrupting complete molecular sequences $x_0$ using the backbone's forward process (Equation~\ref{eq:forward}). Each corrupted sequence retains the label $y_{\mathrm{RA}}(x_0)$ assigned to its corresponding complete molecule, allowing the predictor to learn from planner supervision across noise levels.
% Under Equation~\ref{eq:ra-label} the population optimum of this objective is
% \begin{equation}
%   p_\theta(y_{\mathrm{RA}}=1\mid x_t,t)
%   \;=\;
%   \mathbb{E}\bigl[y_{\mathrm{RA}}(X_0)\mid X_t=x_t\bigr]
%   \;=\;
%   h_t(x_t),
%   \label{eq:predictor-is-h}
% \end{equation}
% so that $p_\theta(\,\cdot\mid x_t,t)$ estimates $h_t(x_t)=\mathbb{E}[y_{\mathrm{RA}}(X_0)\mid X_t=x_t]$and the supervision target is the planner verdict of the molecule that sequence was masked from. Architecture, training, and diagnostics are given in Appendix~\ref{app:predictor}.

\subsection{SynGuide}
\label{sec:guidance}

We introduce \textit{SynGuide}, a planner-supervised guidance method for masked discrete diffusion with a frozen GenMol backbone. Inspired by the Taylor approximation used in predictor guidance (Equations~\ref{eq:nisonoff} and~\ref{eq:tag}), SynGuide updates the denoiser logits using gradients of the predicted target probability. The predictor evaluates a soft clean-sequence estimate constructed from the denoiser output, and gradients are propagated through this estimate to the logits.

Let $\ell_t\in\mathbb{R}^{L\times S}$ denote the denoiser logits for a sequence of length $L$ and vocabulary size $S$, and let $q_t=\operatorname{softmax}(\ell_t)$, with softmax applied over the vocabulary dimension. Let $M_t\in\{0,1\}^{L}$ indicate masked positions, with broadcasting over the vocabulary dimension where needed. We construct the predictor input as
\begin{equation}
  \hat{x}_0
  \;=\;
  M_t\odot q_t+(1-M_t)\odot\operatorname{onehot}(x_t),
  \label{eq:x0}
\end{equation}
where $\odot$ denotes element-wise multiplication. Thus, masked positions are represented by the denoiser's predicted token distributions, while unmasked positions retain their observed token. The RA predictor assigns the score $p_\phi(y_{\mathrm{RA}}=1\mid\hat{x}_0)$. For position $i$, let $u_i\in\mathbb{R}^{S}$ denote the gradient of its log-probability with respect to $\hat{x}_{0,i}$. Applying the chain rule through the softmax gives:
\begin{equation}
  \nabla_{\ell_{t,i}}\log p_\phi(y_{\mathrm{RA}}{=}1\mid\hat{x}_0)
  \;=\;
  M_{t,i}\;q_{t,i}\odot\Bigl(u_i-\langle q_{t,i},u_i\rangle\mathbf{1}\Bigr),
  \label{eq:grad}
\end{equation}
where $\mathbf{1}$ is the all-ones vector. This gradient quantifies how changes to the denoiser logits affect the predicted accessibility of the soft clean-sequence estimate.

% \paragraph{Combining objectives.}
For multi-objective guidance, we combine the predictors through a weighted sum of log-probabilities, corresponding to a product of predicted probabilities raised to their respective weights. For each objective $k$, we compute
$g_k=\nabla_{\ell_t}\log p_{\phi_k}(y_k=1\mid\hat{x}_0)$. To account for differences in gradient scale across predictors, we normalize each gradient by its root-mean-square magnitude over masked position–vocabulary coordinates:
\begin{equation}
\bar{g}_k
=
\frac{g_k}
{\operatorname{RMS}_{M_t}(g_k)+\epsilon}.
\label{eq:grad-normalization}
\end{equation}
The guided logits are then
\begin{equation}
  \ell_t^{\mathrm{guided}}
  \;=\;
  \ell_t+\gamma s\,M_t\odot\sum_k\lambda_k\bar g_k ,
  \label{eq:logits}
\end{equation}

The two objectives are retrosynthetic accessibility, estimated by the predictor, and target-specific docking, estimated by a binary predictor with the same architecture and training corruption process. We use nonnegative weights satisfying $\lambda_{\mathrm{syn}}+\lambda_{\mathrm{bind}}=1$. Unless otherwise stated, we set $\lambda_{\mathrm{syn}}=0.3$, $\gamma=2$, $s=0.028$, and $\epsilon=10^{-12}$, where $\gamma$ controls guidance strength and $s$ sets the base update scale. The mask restricts logit updates to masked positions, and revealed tokens remain unchanged during sampling. The backbone parameters remain frozen, and no planner calls are required during generation. The backbone, the planner and the gradient-guidance family we build on all pre-exist; correcting clean-prediction logits with a reward gradient is the update introduced by GILC \citep{dou2026plug}. Additional implementation details are provided in Appendix~\ref{app:guidance}.

% \paragraph{Parallel decoding.}
% Equation~\ref{eq:doob-rate} governs a CTMC in which one token changes at a
% time, whereas GenMol unmasks several positions per step. Applying the
% per-token bias of Equation~\ref{eq:logits} to a simultaneous update
% factorizes the joint ratio across the co-decoded positions, which is exact only
% when their contributions to $\log h_t$ do not interact. The approximation
% tightens as the number of positions revealed per step decreases.

% We now instantiate Equation~\ref{eq:doob-rate} on the frozen backbone. Two approximations separate the exact rate reweighting from a practical sampler, and we state both.

% \subsection{Multi-objective guidance.} 
% We jointly build guidance for retrosynthetic accessibility and binding affinity. We evaluate multi-objective guidance on protein targets ACAA1, c-MET, and BRD4(2), fixing $\gamma=2$ and sweeping $\lambda_{\text{syn}} \in \{0, 0.15, 0.4, 0.7, 1\}$. Here, $\lambda_{\text{syn}}=1$ corresponds to RA-only guidance, $\lambda_{\text{syn}}=0$ to binding-only guidance, and intermediate values trade off the two objectives. For the binding objective, we train a classifier for each target labeled according to their binding score using AutoDock4~\citep{morris2009autodock4} (with fixed threshold). The binding classifiers use the same architecture and forward-masking procedure as the $Y_{500}$ classifier.

\section{Experiments}
\label{sec:experiments}

We evaluate whether planner-supervised guidance improves retrosynthetic accessibility while retaining useful docking scores. We first compare SynGuide with molecular generators across three protein targets (\S\ref{sec:main-results}). We then compare guidance mechanisms on the same frozen backbone (\S\ref{sec:mechanisms}), test whether the gains persist under an independent planner (\S\ref{sec:crossplanner}), and examine the objective weights and planner budget (\S\ref{sec:ablation}).

\subsection{Experimental setup}

\paragraph{Protein targets.}
We evaluate on three protein targets: the peroxisomal thiolase ACAA1, the c-MET kinase domain, and the second bromodomain of BRD4, denoted BRD4(2). Each target has its own fixed docking grid and score threshold.

\paragraph{Retrosynthesis planner.} We define a molecule as solved when AiZynthFinder finds a route within $B{=}500$ Monte Carlo tree search iterations. The evaluation uses the USPTO and RingBreaker expansion policies \citep{thakkar2019datasets}, the USPTO filter, and a 17.4-million-molecule ZINC stock \citep{irwin2020zinc}. All methods are evaluated with this configuration. A solve is therefore a planner outcome under a fixed budget and stock, rather than experimental evidence of synthesis. Appendix~\ref{app:panel} re-examines the same molecules under four other accessibility measures, three of which involve no planner at all.

\subsection{Evaluation protocol}

\paragraph{Docking evaluation.}  We dock each generated molecule with AutoDock-GPU using fixed target-specific grids \citep{morris2009autodock4,santos2021accelerating}. Each evaluation uses one run with a fixed seed. We report the AutoDock4 energy of the best-ranked pose in kcal/mol; lower scores are preferred, and positive energies are clipped to zero. For each target, we specify a docking-score threshold $\tau$ to operationally define a ``good binder'', which gives $\tau=-6.61$, $-7.58$, and $-8.06$ kcal/mol for ACAA1, c-MET, and BRD4(2), respectively. These computational scores are proxies for binding, not measured affinities.

\subsection{Synthesizability and binding affinity}
\label{sec:main-results}
\paragraph{Setup.}
Each method generates three seeds of $1000$ molecules. After deduplicating, the number evaluated may be fewer than 1{,}000. All reported fractions and docking statistics are computed over the resulting unique molecules for each group. We use the same docking grids and AiZynthFinder configuration for every method. Unguided GenMol is the backbone control; SAFE-GPT \citep{noutahi2024gotta} uses the same SAFE representation with autoregressive generation. TAGMol \citep{dorna2024tagmol} uses property predictors to guide a protein-conditioned 3D diffusion model during sampling. RxnFlow \citep{seo2025generative} uses a GFlowNet to assemble molecules through reaction templates and purchasable building blocks. ToolMol \citep{zhou2026toolmol} combines a multi-objective genetic algorithm with an LLM agent that modifies molecules using chemical tools. We report two SynGuide settings: RA-only guidance ($\lambda_{\mathrm{syn}}{=}1$) and combined RA and docking guidance ($\lambda_{\mathrm{syn}}{=}0.3$). Dock. is the mean score over the unique molecules of a group; Top-$1$, the other order statistics and \%$\leq\tau$, the fraction of those molecules at or below $\tau$ that forms the docking term inside Hit, are reported in Appendix~\ref{app:extk}. Synth. is the fraction of those molecules for which AiZynthFinder finds a route within the fixed budget; and Hit is evaluated per molecule as the fraction satisfying both conditions at once, $\mathrm{mean}\!\left(\mathrm{solved}\wedge(\mathrm{ds}_{\min}\le\tau)\right)$. Table~\ref{tab:main} reports, for each target, the mean and the standard deviation across the three generation seeds. Section~\ref{app:tau} sweeps $\tau$: SynGuide leads on all three targets at this operating point and at the 25th percentile, while below roughly the 10th percentile SAFE-GPT overtakes it on c-MET and BRD4(2), so the ordering of the methods is not stable across the whole range.

\vspace{-1.1 em}
\paragraph{Results.} Table~\ref{tab:main} summarizes the main results. The two objectives are in tension in the backbone's own output: among the $8{,}374$ unique molecules in the unguided pools, $\mathrm{corr}(\mathrm{solved},\mathrm{ds}_{\min}) = +0.196$ ($+0.153$ on ACAA1, $+0.230$ on BRD4(2) and $+0.271$ on c-MET). Because $\mathrm{ds}_{\min}$ is lower-is-better, a positive coefficient indicates that the planner solves better-docking molecules less often. This suggests that improving one objective may come at the expense of the other unless a method reshapes the frontier rather than simply reweighting it.

With RA-only guidance, SynGuide raises the solve rate from $70.7\%$ to $87.9\%$ on BRD4(2), from $70.8\%$ to $87.5\%$ on ACAA1, and from $70.7\%$ to $87.9\%$ on c-MET. These per-target figures are from the generation campaign of Table~\ref{tab:main}. The abstract and conclusion instead quote the mechanism comparison of Section~\ref{sec:mechanisms}, in which every mechanism is run on a single generated set under one matched protocol and the solve rate rises from $71.3\%$ to $87.3\%$, a relative increase of $22.4\%$. The two are separate generation runs, and we quote the smaller, matched-protocol figure throughout. Docking scores become less favorable on all three targets, in the reported mean and in the Top-1 statistic of Appendix~\ref{app:extk} alike, illustrating the cost of optimizing only for retrosynthetic accessibility. The opposite single-objective setting shows the complementary trade-off: docking-only guidance lowers the solve rate to $46.3\%$ (Table~\ref{tab:planners}), below the unguided rate of $70.7\%$. Neither single-objective setting is satisfactory on its own; the combined objective is designed to address this trade-off.

With combined guidance, the hit rate rises from 18.6\% to 45.6\% on BRD4(2), from 20.9\% to 52.2\% on ACAA1, and from 18.8\% to 47.4\% on c-MET. These are relative increases of 145.2\%, 149.8\%, and 152.1\%, and the resulting hit rates exceed those of every other method in Table~\ref{tab:main}, the closest being SAFE-GPT at 40.4\%, 32.0\%, and 36.8\%. The combined setting improves solve rate over unguided GenMol on ACAA1 and c-MET, while its BRD4(2) solve rate (70.4\%) is similar to the unguided value (70.7\%).

The baselines illustrate different trade-offs. RxnFlow attains both the best mean docking score and the largest fraction below $\tau$ on all three targets --- $91.4$ to $95.0\%$ of its molecules clear $\tau$, against $68.7$ to $70.2\%$ of ours (Appendix~\ref{app:extk}) --- yet it solves only $11.9$ to $17.9\%$, so its hit rate stays below SAFE-GPT's. ToolMol is second on both docking columns and shows the same pattern. SAFE-GPT achieves the second-highest hit rate on every target despite solve rates near $58\%$. No baseline is strong on the binding term and on the planner label at once, which is the trade-off the joint objective addresses. The planner evaluation measures routes found by the specified AiZynthFinder configuration; it does not establish that a route constructed or proposed by another method is experimentally infeasible. RxnFlow assembles molecules from catalogued building blocks using template reactions, so a route exists in its own action space by construction, even if AiZynthFinder cannot rediscover it. Yet planner-free measures point to structural differences in the c-MET pool. RxnFlow molecules have a mean SA score \citep{ertl2009estimation} of $4.37$, and only $32.8\%$ score below $4$, compared with $2.32$ and $98.9\%$ for SynGuide ($\lambda_{\mathrm{syn}}=0.3$). They also contain more three-membered rings ($42.3\%$), and have more rings, atom stereocenters and bridgehead atoms on average ($6.52$, $2.91$ and $1.01$, respectively) than SynGuide molecules ($2.4\%$, $2.62$, $0.52$ and $0.01$, respectively). TAGMol presents the contrasting case: it generates molecules in 3D without a reaction vocabulary, and $42.8\%$ of its molecules contain a ring of size eight or larger.

\providecommand{\meansd}{}\providecommand{\meansdbf}{}
\renewcommand{\meansd}[2]{$#1_{\pm #2}$}
\renewcommand{\meansdbf}[2]{$\mathbf{#1}_{\pm #2}$}
\begin{table}[t]
\caption{De novo molecular design results across three protein targets. Dock. is the mean AutoDock4 score (kcal/mol, $\downarrow$); Synth. is the AiZynthFinder solve rate (\%, $\uparrow$); and Hit is the percentage that are both solved and at or below the target-specific docking threshold $\tau$ ($\uparrow$). Appendix~\ref{app:extk} reports the same pools' order statistics, including Top-1, and the fraction at or below $\tau$. Best results are \textbf{Bold} and second-best are \underline{underlined}.}
\vspace{-\intextsep}
\label{tab:main}
\begin{center}
\begin{small}
\setlength{\tabcolsep}{2pt}
\resizebox{\textwidth}{!}{%
\begin{tabular}{lccccccccc}
\toprule
& \multicolumn{3}{c}{\bf BRD4(2)} & \multicolumn{3}{c}{\bf ACAA1} & \multicolumn{3}{c}{\bf c-MET} \\
\cmidrule(lr){2-4} \cmidrule(lr){5-7} \cmidrule(lr){8-10}
\bf Method & \bf Dock. ($\downarrow$) & \bf Synth. ($\uparrow$) & \bf Hit ($\uparrow$) & \bf Dock. ($\downarrow$) & \bf Synth. ($\uparrow$) & \bf Hit ($\uparrow$) & \bf Dock. ($\downarrow$) & \bf Synth. ($\uparrow$) & \bf Hit ($\uparrow$) \\
\midrule
GenMol & \meansd{-7.53}{0.03} & \meansd{\underline{70.7}}{0.5} & \meansd{18.6}{1.1} & \meansd{-6.22}{0.04} & \meansd{70.8}{0.6} & \meansd{20.9}{0.6} & \meansd{-7.04}{0.03} & \meansd{70.7}{0.5} & \meansd{18.8}{0.4} \\
TAGMol & \meansd{-6.64}{0.01} & \meansd{19.3}{0.4} & \meansd{0.1}{0.1} & \meansd{-7.03}{0.00} & \meansd{4.0}{0.6} & \meansd{0.5}{0.5} & \meansd{-8.03}{0.01} & \meansd{1.3}{0.1} & \meansd{0.2}{0.0} \\
SAFE-GPT & \meansd{-8.54}{0.02} & \meansd{58.0}{2.2} & \meansd{\underline{40.4}}{2.4} & \meansd{-6.69}{0.00} & \meansd{57.8}{2.4} & \meansd{\underline{32.0}}{2.0} & \meansd{-7.83}{0.03} & \meansd{58.0}{2.2} & \meansd{\underline{36.8}}{1.3} \\
RxnFlow & \meansdbf{-9.65}{0.02} & \meansd{17.9}{1.4} & \meansd{15.6}{1.9} & \meansdbf{-7.71}{0.04} & \meansd{13.7}{2.0} & \meansd{11.8}{1.4} & \meansdbf{-9.35}{0.04} & \meansd{11.9}{0.4} & \meansd{10.8}{0.3} \\
ToolMol & \meansd{\underline{-8.99}}{0.05} & \meansd{34.4}{7.1} & \meansd{19.0}{5.2} & \meansd{\underline{-7.18}}{0.18} & \meansd{27.6}{5.4} & \meansd{13.5}{2.6} & \meansd{\underline{-8.32}}{0.14} & \meansd{32.3}{2.4} & \meansd{18.6}{2.2} \\
\midrule
\textbf{SynGuide ($\lambda_{\mathrm{syn}}{=}1$)} & \meansd{-7.35}{0.03} & \meansdbf{87.9}{1.5} & \meansd{19.3}{0.6} & \meansd{-6.15}{0.02} & \meansdbf{87.5}{1.6} & \meansd{24.1}{1.4} & \meansd{-6.85}{0.02} & \meansdbf{87.9}{1.5} & \meansd{20.9}{2.5} \\
\textbf{SynGuide ($\lambda_{\mathrm{syn}}{=}0.3$)} & \meansd{-8.12}{0.04} & \meansd{70.4}{1.5} & \meansdbf{45.6}{1.7} & \meansd{-6.76}{0.04} & \meansd{\underline{78.0}}{0.7} & \meansdbf{52.2}{1.9} & \meansd{-7.61}{0.03} & \meansd{\underline{72.7}}{0.6} & \meansdbf{47.4}{0.9} \\
\bottomrule
\end{tabular}}
% --- rows carried over from the previous version, still commented out ---
% \midrule
% \quad + docking guidance
%  & \meansd{-10.98}{0.18} & -- & -- & \meansdbf{-9.54}{0.82} & -- & -- & \meansd{-11.09}{0.52} & -- & -- \\
% \midrule
% \quad\quad + retrosynthesis post-filtering
%  & -- & -- & -- & -- & -- & -- & -- & -- & -- \\
% \midrule
% \midrule
% Saturn
%  & -- & -- & -- & -- & -- & -- & -- & -- & -- \\
% \midrule
% \midrule
% \textbf{Ours} ($\lambda_{\mathrm{syn}}{=}0$)
%  & \meansd{-10.98}{0.18} & \meansd{37.8}{1.4} & \meansd{23.3}{0.4} & \meansd{-9.54}{0.82} & \meansd{58.6}{1.3} & \meansd{39.4}{0.2} & \meansd{-11.09}{0.52} & \meansd{42.5}{0.9} & \meansd{25.5}{1.5} \\
\end{small}
\end{center}
\vspace{-2 em}
\end{table}

\begin{table}[htb!]
\caption{Guidance mechanisms on frozen GenMol backbone with RA as the sole target ($\lambda_{\mathrm{syn}}{=}1$). Time is wall-clock seconds ($\downarrow$); Validity, Uniq.\ and Synth.\ are percentages ($\uparrow$); Div.\ is the mean pairwise Tanimoto distance over Morgan fingerprints ($\uparrow$); and the final two columns report the mean score of the ten strongest docked molecules and the mean score over all molecules for c-MET (kcal/mol, $\downarrow$). Values are mean $\pm$ standard deviation over three seeds. \textbf{Bold} and \underline{underline} mark the best and second-best among the three predictor-based mechanisms; the unguided backbone and autoguidance are controls and are excluded from that ranking.}
\vspace{-\intextsep}
\label{tab:mechanisms}
\begin{center}
\begin{small}
\resizebox{\textwidth}{!}{%
\begin{tabular}{lccccccc}
\toprule
\bf Method & \bf Time ($\downarrow$)& \bf Validity ($\uparrow$)&
\bf Uniq. ($\uparrow$)& \bf Div. ($\uparrow$)&
\bf Synth. ($\uparrow$)& \bf Top-10 ($\downarrow$)& \bf Mean ($\downarrow$)\\
\hline \\[-1.8ex]
Unguided & $53.0${\scriptsize$\pm1.0$} & $99.9${\scriptsize$\pm0.1$} & $94.9${\scriptsize$\pm1.1$} & $0.868${\scriptsize$\pm0.011$} & $71.3${\scriptsize$\pm0.7$} & $-9.46${\scriptsize$\pm0.21$} & $-7.05${\scriptsize$\pm0.05$} \\
Autoguidance & $62.6${\scriptsize$\pm1.0$} & $99.0${\scriptsize$\pm0.4$} & $93.5${\scriptsize$\pm0.5$} & $0.896${\scriptsize$\pm0.006$} & $65.1${\scriptsize$\pm1.9$} & $-9.31${\scriptsize$\pm0.07$} & $-6.17${\scriptsize$\pm0.06$} \\
% Best-of-$N$ & $573.4${\scriptsize$\pm2.6$} & $\mathbf{100.0}${\scriptsize$\pm0.0$} & $85.5${\scriptsize$\pm1.3$} & $0.840${\scriptsize$\pm0.005$} & $\mathbf{97.5}${\scriptsize$\pm0.9$} & $-9.14${\scriptsize$\pm0.14$} & $-6.88${\scriptsize$\pm0.04$} \\
SVDD  & $103.9${\scriptsize$\pm1.0$} & $\underline{99.7}${\scriptsize$\pm0.2$} & $88.9${\scriptsize$\pm1.6$} & $\underline{0.857}${\scriptsize$\pm0.004$} & $\mathbf{91.8}${\scriptsize$\pm0.4$} & $-9.36${\scriptsize$\pm0.04$} & $-6.98${\scriptsize$\pm0.03$} \\
D-CBG & $\mathbf{67.0}${\scriptsize$\pm1.7$} & $\mathbf{99.9}${\scriptsize$\pm0.1$} & $\mathbf{95.3}${\scriptsize$\pm0.7$} & $\mathbf{0.877}${\scriptsize$\pm0.019$} & $74.4${\scriptsize$\pm1.2$} & $-9.32${\scriptsize$\pm0.19$} & $-7.05${\scriptsize$\pm0.04$} \\
\textbf{SynGuide} & $\underline{68.9}${\scriptsize$\pm3.8$} & $\underline{99.7}${\scriptsize$\pm0.1$} & $\underline{94.0}${\scriptsize$\pm0.3$} & $0.846${\scriptsize$\pm0.008$} & $\underline{87.3}${\scriptsize$\pm1.0$} & $-9.13${\scriptsize$\pm0.12$} & $-6.86${\scriptsize$\pm0.03$} \\
\bottomrule
\end{tabular}}
\end{small}
\end{center}
\end{table}

\subsection{Guidance mechanisms}
\label{sec:mechanisms}
\paragraph{Setup.} We next isolate how the distilled signal is used during sampling. we use the same frozen GenMol backbone and sampling schedule throughout and guide only toward RA ($\lambda_{\mathrm{syn}}{=}1$). SVDD \citep{NEURIPS2025_899af0d6}, D-CBG \citep{schiff2025simple}, and SynGuide use the same planner-supervised predictor. Autoguidance \citep{karras2024guiding} does not use this predictor and tests whether modifying the backbone's own predictions improves the same outcomes. We compare:

\begin{itemize}
% \item \textbf{Best-of-$N$} ($N{=}10$). Draw $N$ completed molecules and retain the
%       one ranked highest by the predictor. Because it evaluates only completed
%       molecules, where the predictor is most accurate, this is a strong post-hoc
%       filtering baseline.
\vspace{-1 em}
\item \textbf{Autoguidance}. Extrapolate away from a degraded copy of the backbone without consulting the RA predictor (more detailed description in Appendix \S\ref{app:autoguidance}).
\item \textbf{SVDD}. At each denoising step, draw $M$ candidate continuations and retain the one with the highest predicted value, without using gradients. We follow the reference implementation with $M{=}10$ and argmax selection.
\item \textbf{D-CBG}. A first-order Taylor expansion of $\log p(y\mid z_t)$ converts one backward pass into an additive, per-token logit bias.
\end{itemize}

% \paragraph{Computational cost.}
% Wall-clock time depends on hardware and on how well each mechanism parallelizes.
% We therefore report both time and the realized number of predictor evaluations,
% following the oracle-budget convention of \citet{gao2022pmo}. Best-of-$N$ evaluates
% only completed molecules; SVDD evaluates multiple candidates at every step; D-CBG
% and our method require one predictor backward pass per step; and unguided sampling
% and autoguidance make no predictor calls. These counts provide the appropriate
% context for solve rate: methods should be compared by both the improvement they
% achieve and the amount of distilled planner signal they consume.

% D-CBG is the closest mechanistic comparison because it uses the same classifier
% and intervenes at every denoising step. The methods differ only in their local
% approximation: D-CBG expands around the current state, whereas ours differentiates
% through the denoiser's prediction. D-CBG was developed for uniform-noise diffusion,
% where every token remains editable. Under absorbing-state diffusion, its expansion
% can act only on positions that are still masked.

% Autoguidance instead compares the backbone with a deliberately degraded copy and
% never reads the planner predictor. It therefore measures whether sharpening the
% backbone distribution alone improves routability, providing a reference for how
% much of the gain can be attributed specifically to planner supervision.
% Appendix~\ref{app:autoguidance} describes the degraded model and the corresponding
% quality check.

\vspace{-1.1 em}
\paragraph{Results.} Table~\ref{tab:mechanisms} compares wall-clock cost, validity, solve rate, and docking under RA-only guidance. SynGuide raises the solve rate from 71.3\% for unguided sampling to 87.3\%, a relative increase of $22.4\%$, at 68.9 seconds versus 53.0 seconds. SVDD achieves the highest solve rate (91.8\%) but takes 103.9 seconds. D-CBG uses the same predictor and takes a similar 67.0 seconds, yet reaches 74.4\%. Thus, differentiating through the denoiser's soft clean prediction yields a 12.9-point higher solve rate than guidance on the current masked state at comparable wall-clock cost. Validity remains at least 99.7\% for all three predictor-based methods.

Autoguidance serves as a control rather than a competing mechanism. It uses the same logit-modification framework but no planner signal, testing whether sharpening the backbone’s own distribution can reproduce the outcomes attributed to planner supervision. The results do not support this alternative: autoguidance solves $65.1\%$ of molecules, below the unguided rate of $71.3\%$, and reduces validity from $99.9\%$ to $99.0\%$. We draw no broader claim from this row. Its diversity, the highest in the table at $0.896$, does not indicate better generation because it coincides with the lowest solve rate.

We report c-MET docking scores to show collateral changes; no method in this comparison receives docking guidance. SynGuide’s mean score changes from $-7.05$ to $-6.86$ kcal/mol, so its higher solve rate does not imply better docking. Uniqueness is comparable across methods ($88.9$--$95.3\%$). SynGuide has the lowest diversity among those compared ($0.846$, versus $0.868$ for the unguided backbone and $0.877$ for D-CBG), consistent with stronger planner supervision concentrating the samples. That concentration is not a retreat toward the predictor's training data: the guided samples are markedly \emph{less} similar to the predictor's supervision pool than unguided ones, as Appendix~\ref{app:novelty} reports.

\subsection{Cross-planner Evaluation}
\label{sec:crossplanner}
\paragraph{Setup.} Since the RA predictor learns from AiZynthFinder outcomes, an improvement under AiZynthFinder alone could reflect planner-specific optimization. We therefore evaluate the same generated molecules with an independent configuration of Syntheseus \citep{maziarz2024re} and the template-free RootAligned single-step model \citep{zhong2022root}. Both evaluations use the same 17.4-million-molecule ZINC stock and match building blocks by InChIKey. We rank molecules by their docking scores and compute the fraction solved within each top-$k$ subset.

\paragraph{Results.} Table~\ref{tab:planners} reports means and standard deviations across nine target--seed groups (3 targets $\times$ 3 seeds). Over all unique molecules, RA-only guidance raises the AiZynthFinder solve rate from 70.7\% to 87.8\%, while docking-only guidance lowers it to 46.3\%; the first two figures are the Synth.\ values of Table~\ref{tab:main} averaged over the three targets. Every condition's docking-ranked rate falls below its all-molecule rate --- 70.7\% to 45.8\% to 35.6\% for unguided generation, and 87.8\% to 81.6\% to 74.4\% under RA-only guidance --- because ranking by docking score enriches for molecules that are harder to synthesize. The Top-$k$ columns therefore report that selection effect in addition to the effect of guidance, which is why we read the all-unique column as the primary one. Under Syntheseus the ordering is the same on the ranked subsets, with every condition above 94\%.

\begin{table}[htb!]
\centering
\caption{Cross-planner solve rates (\%, $\uparrow$). The All Unique column reports the solve rate over every unique molecule of that condition. The Top-$k$ columns report the $k$ molecules with the lowest docking score in each group. Values are mean $\pm$ standard deviation over three targets $\times$ three seeds. ``RA guidance'' indicates whether retrosynthetic accessibility guided generation. Syntheseus was run only on the docking-ranked subsets, so it has no all-unique column. \textbf{Bold} marks the best row per column.}
\label{tab:planners}
\small
\setlength{\tabcolsep}{4pt}
\begin{tabular}{lc|ccc|cc}
\toprule
& & \multicolumn{3}{c|}{\bf AiZynthFinder} & \multicolumn{2}{c}{\bf Syntheseus} \\
\cmidrule(l){3-5} \cmidrule(r){6-7}
\bf Generation method & \bf RA guidance & \bf All unique & \bf Top-50 & \bf Top-10 & \bf Top-50 & \bf Top-10 \\
\midrule
Unguided     & \ding{55} & \meansd{70.7}{0.5} & \meansd{45.8}{6.0} & \meansd{35.6}{14.2}
                         & \meansd{96.0}{5.3}  & \meansd{93.3}{7.1} \\
Docking-only & \ding{55} & \meansd{46.3}{9.5} & \meansd{28.2}{6.7} & \meansd{25.6}{14.2}
                         & \meansd{94.0}{5.7}  & \meansd{96.7}{5.0} \\
SynGuide ($\lambda_{\text{syn}}=1$) & \ding{51}
                         & \meansdbf{87.8}{1.3} & \meansdbf{81.6}{5.8} & \meansdbf{74.4}{12.4}
                         & \meansdbf{99.8}{0.7} & \meansdbf{100.0}{0.0} \\
\bottomrule
\end{tabular}
\end{table}

The held-out planner is close to its ceiling on this molecule set, limiting what this comparison can establish. It finds routes for $96.8\%$ of the $1{,}478$ evaluated molecules ($99.9\%$ when routes terminating at any catalogue node are accepted), with a median of one model call and $4.7$ seconds per molecule. This median indicates that most molecules are accepted after a single disconnection into the $17.4$-million-molecule stock. Thus, the planners differ mainly in strictness rather than search effort: RootAligned is template-free and we apply no reaction-feasibility filter to its proposals, whereas the AiZynthFinder configuration used for labelling applies the USPTO filter. 

Under AiZynthFinder, RA-only guidance increases the Top-$50$ solve rate by $78.2\%$ relative to unguided generation. Under Syntheseus, the relative increase is only $4.0\%$ ($96.0\%$ to $99.8\%$); the corresponding absolute increase of $3.8$ percentage points is smaller than the unguided group's standard deviation of $5.3$ points. We therefore treat the experiment as inconclusive for transfer and make no claim about the magnitude of a transferred gain.

The experiment does show that the RA-guided samples remain routable under a different planning configuration and that their solve rates vary less across target-seed groups. Under Syntheseus the RA-only standard deviations are $0.0$ at Top-$10$ and $0.7$ at Top-$50$, against $7.1$ and $5.3$ for unguided generation. The methods in Table~\ref{tab:main} were not evaluated with Syntheseus, so this is a comparison within our backbone, not across methods.

\subsection{Ablation Study}
\label{sec:ablation}

\begin{figure}[h]
\begin{center}
\includegraphics[width=\linewidth]{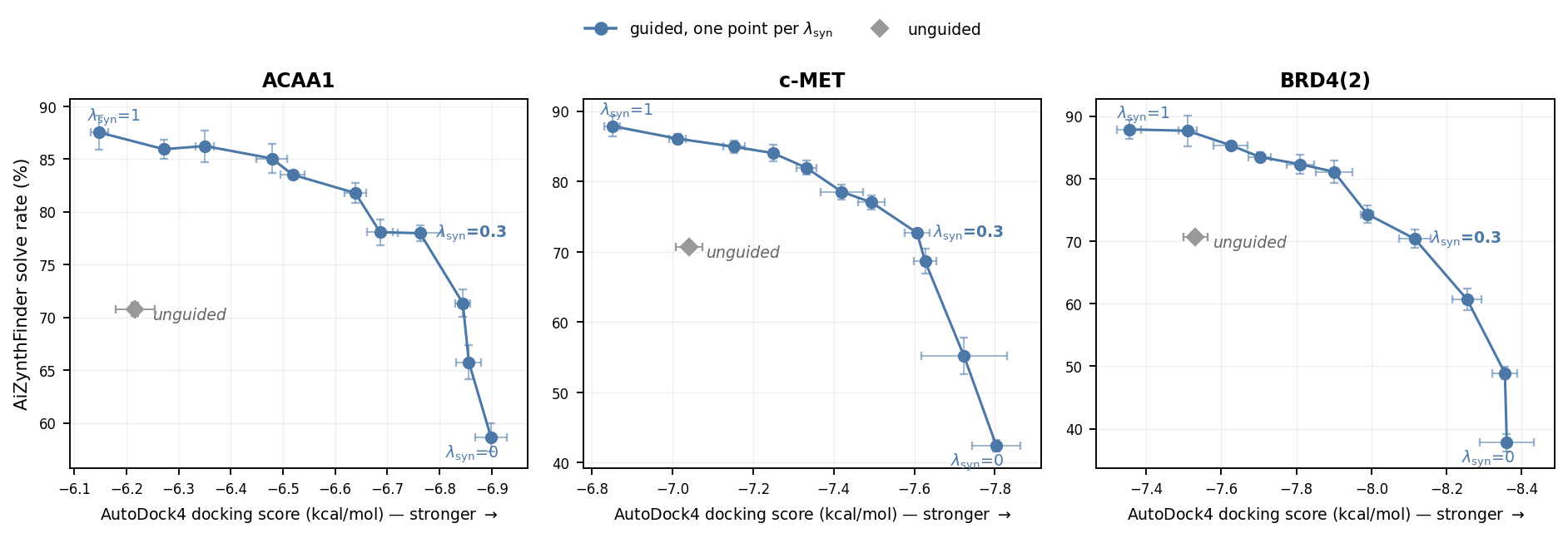}
\end{center}
\caption{AiZynthFinder solve rate versus mean AutoDock4 score as the RA weight $\lambda_{\mathrm{syn}}$ varies, with one panel per target. Blue points denote guided settings and the gray diamond denotes the unguided model. Error bars are Wilson $95\%$ intervals on the solve rate and standard errors on the mean AutoDock score. Each setting generates 1{,}000 molecules per seed before deduplication.}
\label{fig:lambda}
\end{figure}

\paragraph{The objective weight $\lambda_{\mathrm{syn}}$.}
% \label{sec:sa-control}
We vary $\lambda_{\mathrm{syn}}$ while keeping $\lambda_{\mathrm{bind}}=1-\lambda_{\mathrm{syn}}$ and all other sampling settings fixed. Figure~\ref{fig:lambda} plots solve rate against mean docking score. Increasing the RA weight generally improves solve rate while reducing docking performance. Intermediate weights permit a more balanced outcome. This suggests that the learned generator achieves favorable joint performance beyond simple linear interpolation between the two metrics of interest. The \(\lambda_{\text{syn}}=0.4\) operating point for ACAA1 is a notable exception, exhibiting a local inward deviation and indicating less favorable joint performance at this weighting.
\vspace{-1.1 em}

\begin{wrapfigure}{r}{0.45\textwidth}
  % \vspace{-\intextsep}
  \centering
  \includegraphics[width=0.45\textwidth]{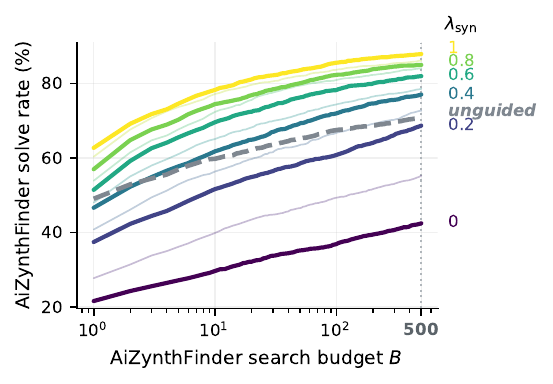}
  \caption{AiZynthFinder solve rate for the same c-MET molecules evaluated at different search budgets $B$. Curves are the $\lambda_{\mathrm{syn}}$ grid in steps of $0.1$; six weights are labelled at the right-hand edge and the remaining five are drawn faint.}
  \label{fig:synth}
  \vspace{-\intextsep}
\end{wrapfigure}

\vspace{-1.1 em}
The docking-only endpoint ($\lambda_{\mathrm{syn}}=0$) also differs by target. Approximately 60\% of its ACAA1 molecules are solved, compared with approximately 40\% for c-MET and BRD4(2); adding RA weight can therefore recover a larger fraction of solved molecules for the latter two targets. The frontier summarizes a trade-off in computational proxies and does not establish experimental synthesis or affinity. Appendix~\ref{app:top3} gives representative molecules.

\paragraph{The planner's search budget $B$.}
% \label{sec:budget-ablation}
We assess whether the relative solve rates depend on the planner budget used for evaluation. For each c-MET generation setting, we evaluate the same molecules at budgets up to $B=500$, using the first iteration at which AiZynthFinder found a route to recover the outcome at each smaller budget. Figure~\ref{fig:synth} shows the solve rate for different RA guidance weights, alongside unguided GenMol; the dotted line marks the $B=500$ budget used in our main results. Solve rates rise with $B$ for every setting, but stronger RA guidance generally maintains a higher solve rate than unguided generation throughout the plotted range. The gain at $B=500$ therefore does not arise solely from the choice of that evaluation budget. These comparisons hold the planner's reaction model and building-block stock fixed. Full results for two other targets can be found in Appendix~\ref{app:budget}.

% \subsection{Future Work}
% \label{sec:future}
% Two directions could extend the effectiveness and applicability of our framework. First, docking performance remains a limitation in the multi-objective setting. Incorporating a pocket-aware backbone or stronger affinity predictors may improve target-specific guidance, while absolute binding free energy \citep[ABFE]{feng2022absolute} calculations and experimental validation could provide more rigorous evaluation of selected candidates. Second, extending planner-supervised guidance to other generative frameworks, such as flow matching, would help assess its generality, requiring predictors and guidance rules adapted to their intermediate states and generation dynamics.

\section{Conclusion}
\label{sec:conclusions}
We introduce \textit{SynGuide}, a planner-supervised guidance method for masked discrete diffusion. It distills fixed-budget AiZynthFinder outcomes into a noise-conditioned predictor, allowing a frozen molecular generator to use planner-derived signals at each sampling step without additional planner calls. In a matched comparison, RA-only guidance increased the planner solve rate from $71.3\%$ to $87.3\%$ at comparable sampling cost. Combining accessibility and docking objectives more than doubled the joint hit rate across three protein targets relative to unguided generation. These results show the promise of amortizing planner outcomes into molecular generation.

% Docking performance remains a limitation in the multi-objective setting. A pocket-aware backbone or stronger affinity predictor may improve target-specific guidance, while absolute binding free energy calculations \citep[ABFE]{feng2022absolute} and experimental validation could provide stronger evidence for selected candidates. The guidance rule also has a definite scope, which is narrower than generative modeling in general. It requires two things: a differentiable estimate of the clean sequence at every sampling step, and a set of coordinates that are still free to change, so that the gradient has somewhere to act. Both hold in absorbing-state masked discrete diffusion and in discrete flow matching, where the velocity field is parameterized through a clean-data prediction; we expect the rule to transfer to the latter with only the mask definition changed. Neither holds in a standard autoregressive sampler, where an emitted token is not revisited and no clean-sequence estimate is available to differentiate. For continuous-coordinate 3D diffusion the analogue already exists \citep{liu2026sync}, acting on coordinates rather than logits.

The results also define important limits. We found that retrosynthetic accessibility and docking are in tension. Better-docking molecules are, on average, less often solved by the planner, and optimizing either objective alone degrades the other. The combined objective improves the joint hit rate at the chosen operating point, but method rankings depend on the docking threshold. Moreover, a positive solve label establishes only that a route was found under a particular planner, stock, filter, and search budget; it does not establish that the molecule can be synthesized in a laboratory. Transfer evidence is also inconclusive: the held-out Syntheseus configuration operates near its ceiling, and the study covers only three targets with a frozen generator. Docking scores likewise remain computational proxies, not measurements of binding affinity.

Future work should test SynGuide across broader target panels, generator architectures, and planning configurations with sufficient headroom to distinguish methods, while varying planner strictness, stock, and search budget systematically. Replacing the binary route-found label with route-level evidence—such as substrate-specific reaction feasibility, route length, expected yield, and operational constraints—could better align guidance with experimental synthesis. Finally, prospective synthesis and binding assays are needed to determine whether the method’s computational gains translate into accessible compounds with measured activity. Testing the guidance rule in discrete flow matching and developing pocket-aware predictors could further establish its scope and improve the balance between synthesizability and binding.

\subsection*{AI use statement}
In this work, we used generative AI tools for minor editing of academic writing, such as drafting and refining sections. We have reviewed all AI-assisted work. We have not used generative AI tools for scientific claims, and methodological contributions. We take responsibility for the final content of this work, including text, claims, or artifacts produced with the aid of generative AI.

\subsection*{Ethics statement}
This work adheres to the ICLR Code of Ethics.
We recognize that the methods presented here, like most advances in machine learning, could potentially be applied in ways that cause harm, for example, if deployed without adequate evaluation on the generated molecule samples. We encourage practitioners to carefully assess potential misuse before deploying systems built on this work.

\subsection*{Reproducibility statement}
We have taken several steps to ensure the reproducibility of our work. We use the publicly available GenMol V2 checkpoint as the frozen backbone. The implementation details of our proposed framework, including model configurations, training protocols, and evaluation metrics, are described in Section~\ref{sec:experiments}. The CASP planner configuration (budget, policies, stock) and the docking protocol
are also specified in Section~\ref{sec:experiments}. To facilitate replication, we release the source code and experiment scripts in supplementary material. Additional information is also included in the appendix. Together, these resources ensure that our results can be independently verified and extended.

\newpage
\bibliography{iclr2027_conference}
\bibliographystyle{iclr2027_conference}

\newpage
\appendix

\section*{Table of Contents}
\vspace{-0.5em}
\begin{appendixtocfont}
\begin{itemize}[left=1.5em, label=--, itemsep=0.5em, topsep=0.2em]
    \item \textbf{\hyperref[app:guidance]{\ref*{app:guidance}: \nameref*{app:guidance}}} \dotfill \pageref{app:guidance}
    \begin{itemize}[left=2.5em, label=$\bullet$]
        \item \hyperref[app:rate]{\ref*{app:rate}: \nameref*{app:rate}} \dotfill \pageref{app:rate}
        \item \hyperref[app:weights]{\ref*{app:weights}: \nameref*{app:weights}} \dotfill \pageref{app:weights}
    \end{itemize}

    \item \textbf{\hyperref[app:predictor]{\ref*{app:predictor}: \nameref*{app:predictor}}} \dotfill \pageref{app:predictor}

    \item \textbf{\hyperref[app:sensitivity]{\ref*{app:sensitivity}: \nameref*{app:sensitivity}}} \dotfill \pageref{app:sensitivity}
    \begin{itemize}[left=2.5em, label=$\bullet$]
        \item \hyperref[app:budget]{\ref*{app:budget}: \nameref*{app:budget}} \dotfill \pageref{app:budget}
        \item \hyperref[app:tau]{\ref*{app:tau}: \nameref*{app:tau}} \dotfill \pageref{app:tau}
    \end{itemize}

    \item \textbf{\hyperref[app:extk]{\ref*{app:extk}: \nameref*{app:extk}}} \dotfill \pageref{app:extk}

    \item \textbf{\hyperref[app:autoguidance]{\ref*{app:autoguidance}: \nameref*{app:autoguidance}}} \dotfill \pageref{app:autoguidance}

    \item \textbf{\hyperref[app:top3]{\ref*{app:top3}: \nameref*{app:top3}}} \dotfill \pageref{app:top3}

    \item \textbf{\hyperref[app:priorart]{\ref*{app:priorart}: \nameref*{app:priorart}}} \dotfill \pageref{app:priorart}

    \item \textbf{\hyperref[app:novelty]{\ref*{app:novelty}: \nameref*{app:novelty}}} \dotfill \pageref{app:novelty}

    \item \textbf{\hyperref[app:panel]{\ref*{app:panel}: \nameref*{app:panel}}} \dotfill \pageref{app:panel}

    \item \textbf{\hyperref[app:design]{\ref*{app:design}: \nameref*{app:design}}} \dotfill \pageref{app:design}
\end{itemize}
\end{appendixtocfont}

\section{Guidance formulation and implementation}
\label{app:guidance}

\subsection{From rate reweighting to a token-logit update}
\label{app:rate}
For a target event $y$ and a candidate jump from $x_t$ to $\tilde{x}$, discrete
predictor guidance reweights the unconditional transition rate by a likelihood
ratio \citep{nisonoff2025unlocking,schiff2025simple}:
\begin{equation}
 R_t^{(y)}(x_t,\tilde{x})
 =R_t(x_t,\tilde{x})
 \exp\!\left\{\gamma\sum_k\lambda_k
 \left[\log p_k(y_k\mid\tilde{x},t)-\log p_k(y_k\mid x_t,t)\right]\right\}.
\label{eq:app-rate}
\end{equation}
Here $\gamma=1/T$ is the inverse guidance temperature and $\lambda_k$ is the
weight assigned to objective $k$. We use two Bernoulli events: a route is found
within $B=500$ planner iterations, and the target-specific docking threshold is
met. Both therefore contribute log probabilities in nats rather than mixing a
binary likelihood with a regression score.

Evaluating the likelihood difference for every token substitution would require
one predictor call per candidate. Taylor-approximated guidance (TAG) replaces
these evaluations with a first-order expansion around a differentiable one-hot
state, so one backward pass yields a bias for every token. Our implementation
uses the denoiser's clean prediction rather than the current masked state. If
$\ell_t$ are the denoiser logits, $q_t=\operatorname{softmax}(\ell_t)$, and
$M_t$ marks positions that remain masked, the predictor input is
\begin{equation}
 \hat{x}_0=M_t\odot q_t+(1-M_t)\odot\operatorname{onehot}(x_t).
\end{equation}
For objective $k$, we compute
$g_k=\nabla_{\ell_t}\log p_k(y_k=1\mid\hat{x}_0,t=1)$ and normalize it by its
root-mean-square magnitude over masked token--vocabulary coordinates,
$\bar g_k=g_k/(\operatorname{RMS}_{M_t}(g_k)+\epsilon)$. Querying the predictor at
$t=1$, the clean limit, rather than at the current diffusion time is a simplification; Appendix~\ref{app:design} measures it and finds no effect. The update used in all
main experiments is
\begin{equation}
 \ell_t^{\mathrm{guided}}
 =\ell_t+\gamma s\,M_t\odot\sum_k\lambda_k\bar g_k ,
\label{eq:app-logits}
\end{equation}
with $\gamma=2$, $s=0.028$, and $\epsilon=10^{-12}$. The mask ensures that an
absorbing-state diffusion process never revises a token after it has been
unmasked. Normalizing each objective before summation prevents the sharper
classifier from dominating solely because its raw gradients are larger.

\subsection{Weights and sampling-time composition}
\label{app:weights}
We constrain $\lambda_{\mathrm{syn}}+\lambda_{\mathrm{dock}}=1$. The main method
uses $(\lambda_{\mathrm{syn}},\lambda_{\mathrm{dock}})=(0.3,0.7)$. Synthesis-only mechanism comparisons
set $\lambda_{\mathrm{syn}}=1$, while docking-only generation sets
$\lambda_{\mathrm{syn}}=0$. The GenMol parameters are frozen in every case.
Adding an objective therefore changes neither the backbone nor its training
data: it adds one predictor, one normalized gradient term in
Equation~\ref{eq:app-logits}, and one scalar weight.

\section{Noise-conditioned predictors}
\label{app:predictor}

\paragraph{Architecture.}
The RA predictor is a Bernoulli classifier
$p_\theta(y_{\mathrm{RA}}=1\mid x_t,t)$. Token and positional embeddings are
summed with a two-layer SiLU time embedding and passed through a three-layer,
four-head Transformer encoder with hidden width 192, feed-forward width 768,
dropout 0.1, and maximum sequence length 128. Mean pooling over non-padding
tokens is followed by a two-layer MLP that outputs one logit. The
target-specific docking predictors use the same architecture and classify
whether $\mathrm{ds}_{\min}\le\tau$.

\paragraph{Training data and corruption.}
The RA training set contains 9{,}321 GenMol-V2 molecules labelled by
AiZynthFinder, of which 72.4\% satisfy $y_{\mathrm{RA}}=1$. We use a stratified
90/10 train--validation split. Each training example retains the label of its
complete molecule but presents a partially masked bracket-SAFE sequence to the
network: 20\% of draws are clean and the remainder sample a continuous noise
level uniformly from $[0,1]$ under GenMol's masking process. Half of the batches
are represented as one-hot tensors so that training also covers the
differentiable inputs used by TAG. We optimize class-weighted binary
cross-entropy for 20 epochs with AdamW, batch size 64, learning rate
$3\times10^{-4}$, weight decay $10^{-4}$, cosine decay, and gradient clipping at
1.0.

\begin{figure}[t]
\centering
\includegraphics[width=\textwidth]{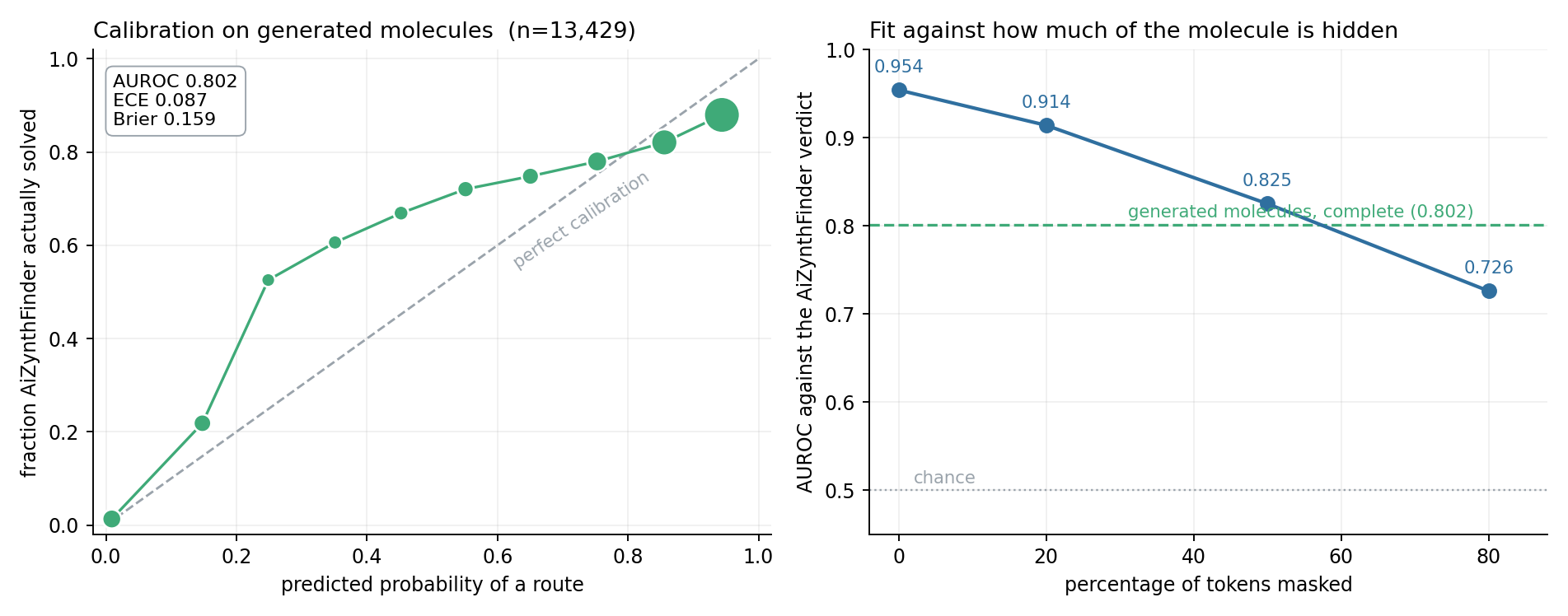}
\caption{RA predictor diagnostics. Left: calibration on 13{,}429 generated
molecules spanning unguided and guided conditions, all labelled by
AiZynthFinder. Marker area is proportional to the number of molecules in each
probability bin. Right: held-out AUROC as an increasing fraction of the SAFE
tokens is masked. Complete-sequence discrimination is high (AUROC 0.954), and
the predictor remains informative with 50\% and 80\% masking (0.825 and 0.726).
On generated complete molecules the distribution-shifted AUROC is 0.802, with
ECE 0.087 and Brier score 0.159.}
\label{fig:predictor-fit}
\end{figure}

\paragraph{Diagnostic interpretation.}
The predictor is most accurate near the end of denoising, when most molecular
structure is visible, but remains above chance early enough to provide a
directional signal. The calibration curve also shows that the predictor is not
a replacement for final planner evaluation: on newly generated molecules its
probabilities are informative but imperfect. We therefore use it only for
sampling and compute every reported Solve value with AiZynthFinder.

\section{Additional sensitivity analyses}
\label{app:sensitivity}

\subsection{Planner search budget}
\label{app:budget}

\begin{figure}[t]
\centering
\includegraphics[width=\textwidth]{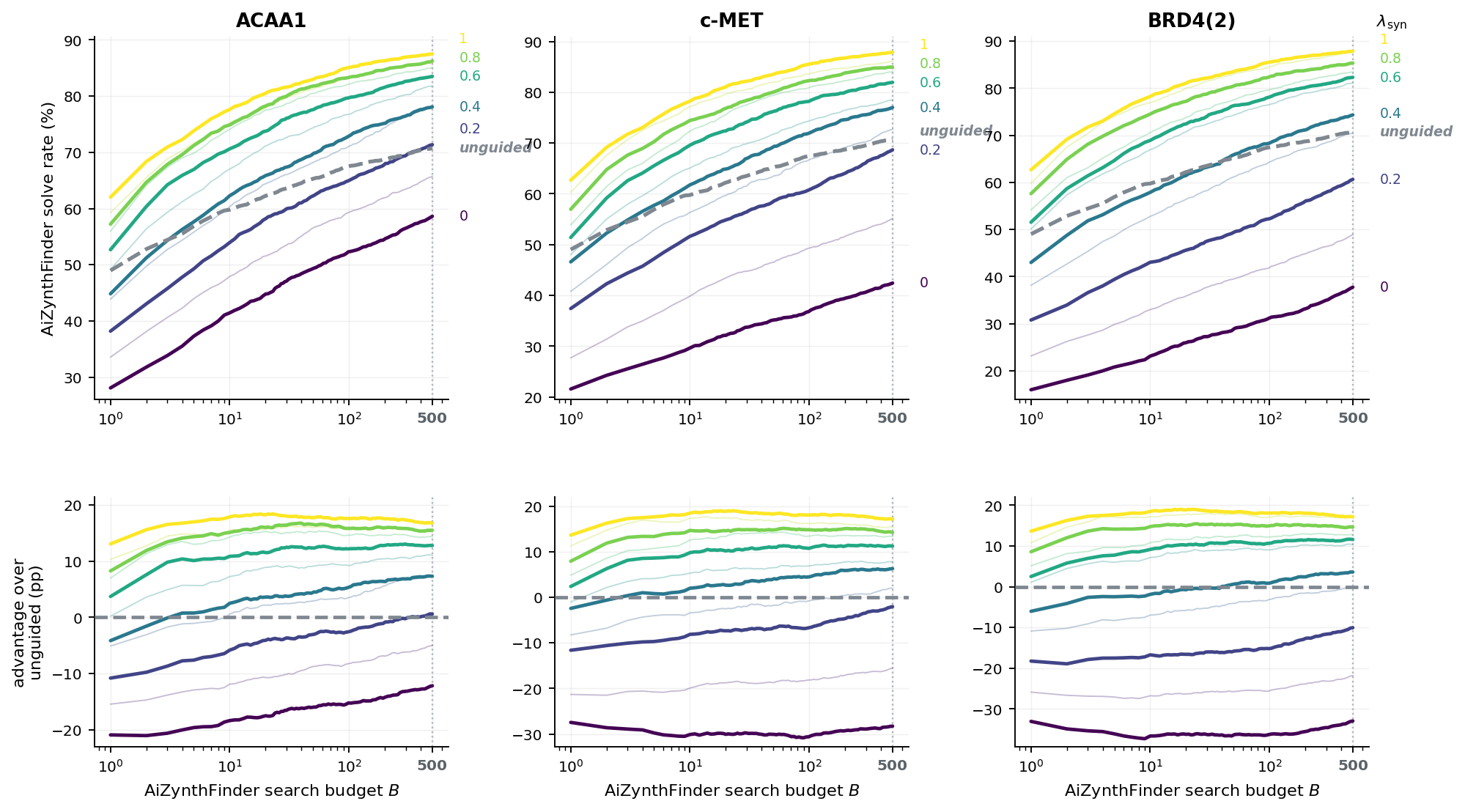}
\caption{AiZynthFinder solve rate as a function of evaluation search budget for ACAA1, c-MET, and BRD4(2). Each curve evaluates a fixed set of generated molecules; only the planner budget $B$ varies. Because searches run to $B=500$ record when the first route is found, outcomes at smaller budgets can be recovered without rerunning the planner. The dotted line marks the $B=500$ budget used to define the training label. Curves are the $\lambda_{\mathrm{syn}}$ grid in steps of $0.1$: six weights are drawn in full and labelled at the right-hand edge, and the remaining five are shown as faint lines. \textbf{Top:} solve rate. \textbf{Bottom:} the same curves as an advantage over unguided generation at the same budget. The advantage is close to flat in $B$ --- at $\lambda_{\mathrm{syn}}{=}1$ it is already $+13$ points at $B=1$ and $+17$ points at $B=500$ on ACAA1 --- so the ordering is not an artifact of the budget at which the training label was defined. The solve rate saturates above $\lambda_{\mathrm{syn}}\approx0.6$, so those curves lie within $4$--$6$ percentage points of one another at $B=500$.}
\label{fig:budget-generalization}
\end{figure}

Figure~\ref{fig:budget-generalization} tests whether the observed accessibility gains depend on evaluating molecules at the same search budget used to define the RA label. Solve rates increase with $B$ for every generation condition, as additional search allows the planner to find more routes. Nevertheless, conditions with $\lambda_{\mathrm{syn}}\geq 0.7$ remain above unguided generation across the displayed budget range for all three targets. Smaller synthesis weights show a more variable relationship with unguided generation, including curve crossings. Thus, the advantage of stronger RA guidance is visible under both smaller and larger evaluation budgets within the tested range, although the measured solve rate depends on the planner budget.

\paragraph{Cost of the label.} The budget also sets what the supervision costs.
Table~\ref{tab:budget} trains the RA predictor on $\mathbb{1}[\text{first route found within }
B]$ for six budgets and guides at $\lambda_{\mathrm{syn}}{=}1$, scoring every arm with the
full $B{=}500$ planner so that only the training label changes. A label at $B{=}1$ costs
$0.79$ seconds of planner time per molecule against $23.58$ at $B{=}500$, a factor of
$29.7$, and the predictor trained on it reaches AUROC $0.865$ instead of $0.958$. The
downstream solve rate does not fall with the cheaper label; it is measured slightly higher
($90.5\%$ against $87.2\%$). We read that as the $B{=}1$ label being a coarser but
well-aligned target --- it asks only whether a route is found immediately --- rather than as
evidence that a weaker label is better supervision in general, and we note that the spread in
this table is over three predictors per budget rather than over generation seeds.

Two caveats belong with this table. The labels at $B<500$ are \emph{recovered} from the
iteration at which each $B{=}500$ search first found a route, not obtained by rerunning the
planner at a smaller budget; because route-found labels are nested in $B$, the recovered label
is exact, but no separate $B{=}1$ campaign was run. The per-molecule costs are likewise an
attributed cost model, from $1.2$ seconds for a molecule that is solved and $82.3$ seconds for
one that exhausts the full $B{=}500$, rather than wall-clock measurements of six separate
labelling runs.

\paragraph{Raising the budget instead.} We also probed the opposite direction, on the pool
where the label is most likely to be budget-limited: RxnFlow, whose solve rate under our
configuration is the lowest in Table~\ref{tab:main}. We re-ran $100$ RxnFlow molecules that
were unsolved at $B{=}500$ with the iteration limit raised tenfold to $B{=}5000$ and the clock
raised to $3600$ seconds, leaving the expansion policies, filter and stock unchanged. Eleven
of the $100$ were rescued, at a median of $662$ seconds per molecule against $82.3$ seconds to
exhaust $B{=}500$ on such a molecule, so roughly eight times the cost recovers about a ninth
of the unsolved mass. As a control, all $20$ molecules that were already solved at $B{=}500$
remained solved, as they must, since the labels are nested by budget. A tenfold budget
therefore moves the measured solve rate up by a bounded amount at steeply rising cost, and on
the pool most favoured by the change it does not close the gap to the other methods in
Table~\ref{tab:main}.

\begin{table}[htb!]
\caption{Cost of the planner label. Each arm trains the RA predictor on
$\mathbb{1}[\text{first route found within } B]$, recovered from the iteration recorded in the
same $B{=}500$ searches, then guides at $\lambda_{\mathrm{syn}}{=}1$ and is scored by the full
$B{=}500$ planner, so only the training label changes. Mean $\pm$ sd over three predictors per
budget, each trained from a different seed on the same labels. Labelling cost is attributed
planner time per molecule, from $1.2$\,s for a solved molecule and $82.3$\,s for one that runs
the full $B{=}500$. Solve, Validity and Uniqueness in \% ($\uparrow$); Diversity is mean
pairwise Tanimoto distance ($\uparrow$). Every arm carries planner labels for $100\%$ of its
molecules.}
\label{tab:budget}
\begin{center}
\begin{small}
\setlength{\tabcolsep}{4pt}
\begin{tabular}{rrrcccccc}
\toprule
\multicolumn{3}{c}{\bf Label} & \multicolumn{1}{c}{\bf Predictor} & \multicolumn{4}{c}{\bf Generated molecules} \\
\cmidrule(lr){1-3} \cmidrule(lr){4-4} \cmidrule(lr){5-8}
$B$ & s/mol & speed-up & AUROC & Solve & Validity & Uniqueness & Diversity \\
\midrule
$1$   & $0.79$  & $29.7\times$ & $0.865 \pm 0.001$ & $90.5 \pm 0.9$ & $99.3 \pm 0.3$ & $92.4 \pm 1.4$ & $0.842 \pm 0.013$ \\
$5$   & $1.07$  & $22.0\times$ & $0.917 \pm 0.006$ & $88.5 \pm 0.3$ & $99.7 \pm 0.2$ & $92.4 \pm 1.8$ & $0.843 \pm 0.021$ \\
$25$  & $2.10$  & $11.2\times$ & $0.936 \pm 0.005$ & $88.2 \pm 2.0$ & $99.8 \pm 0.2$ & $92.2 \pm 0.7$ & $0.852 \pm 0.001$ \\
$100$ & $5.65$  & $4.2\times$  & $0.937 \pm 0.001$ & $87.9 \pm 1.8$ & $99.8 \pm 0.1$ & $91.5 \pm 1.6$ & $0.855 \pm 0.013$ \\
$300$ & $14.67$ & $1.6\times$  & $0.956 \pm 0.010$ & $86.2 \pm 1.1$ & $99.1 \pm 0.8$ & $92.1 \pm 3.9$ & $0.844 \pm 0.007$ \\
$500$ & $23.58$ & $1.0\times$  & $0.958 \pm 0.004$ & $87.2 \pm 0.9$ & $99.7 \pm 0.1$ & $92.9 \pm 1.8$ & $0.847 \pm 0.017$ \\
\bottomrule
\end{tabular}
\end{small}
\end{center}
\end{table}
\subsection{Docking threshold}
\label{app:tau}
\begin{figure}[ht!]
\centering
\includegraphics[width=\textwidth]{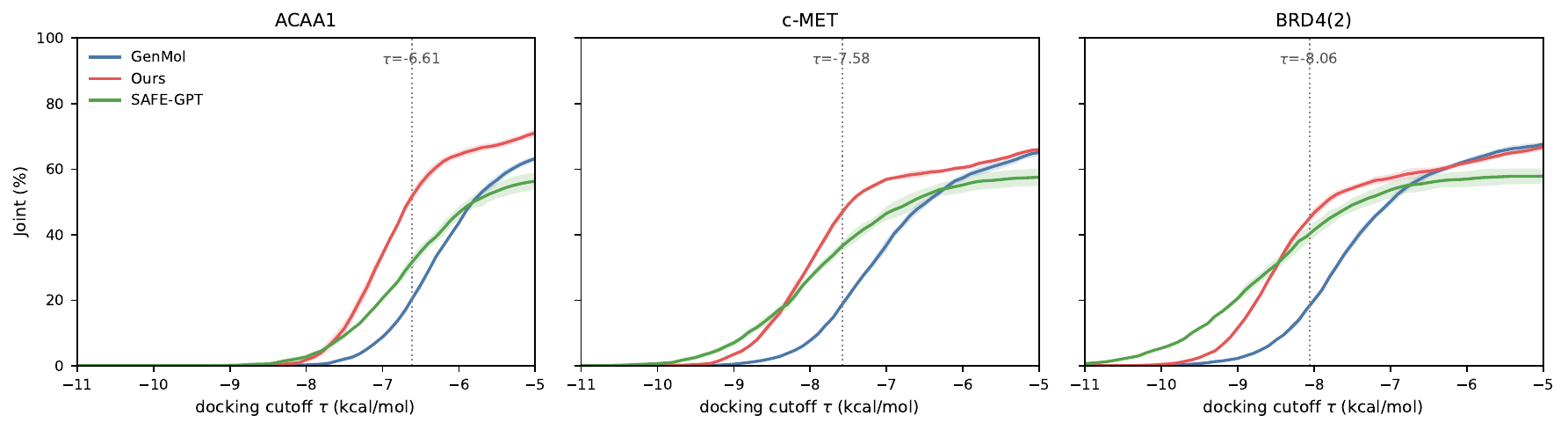}
\caption{Sensitivity of Joint to the target-specific docking cutoff. The
vertical dotted line marks the 42.15th-percentile threshold used in the main
tables. Curves are recomputed from molecule-level docking scores and planner
labels; no model is rerun when the cutoff changes.}
\label{fig:tau-sensitivity}
\end{figure}

As the cutoff is relaxed, all Joint rates rise because more solved molecules
also qualify as docking hits. Across the displayed range, our curve remains
above unguided GenMol on all three targets. The comparison with SAFE-GPT depends
more strongly on the cutoff because SAFE-GPT combines stronger extreme docking
scores with a lower overall solve rate. The crossover lies between the 25th and
the 10th percentile: at the 10th, SAFE-GPT reaches 17.4\% against our 16.3\% on
c-MET and 23.9\% against 16.0\% on BRD4(2), and in the extreme tail ToolMol is
ahead as well. SynGuide is therefore preferable when many molecules that are both
routable and acceptable binders are wanted, and SAFE-GPT when the extreme-affinity
tail is the objective. The main conclusion relative to the
matched GenMol backbone is therefore not an artefact of the selected percentile.

% \begin{figure}[t]
% \centering
% \includegraphics[width=\textwidth]{figures/lambda_tradeoff.pdf}
% \caption{Effect of the synthesis weight on each target, averaged over three
% seeds. Solve and Joint use measured AiZynthFinder outcomes; mean
% $\mathrm{ds}_{\min}$ uses AutoDock-GPU (more negative is better). Increasing
% $\lambda_{\mathrm{syn}}$ raises Solve while weakening mean docking, and the
% combined Joint metric is maximized at $\lambda_{\mathrm{syn}}=0.3$ on all three
% targets (vertical dashed line).}
% \label{fig:lambda-tradeoff}
% \end{figure}

\section{Extended k for the main comparison}
\label{app:extk}

Table~\ref{tab:main} reports one docking statistic per target. This appendix reports four. SAFE-GPT
holds every docking column on every target, and the margin widens rather than closes
as $k$ grows, so its advantage is a property of its population and not of a few
outliers. Our method is ahead of unguided GenMol at $k=100$ on all three targets,
by 0.46, 0.37, and 0.42 kcal/mol on BRD4(2), ACAA1, and c-MET; at $k=1$ the same
comparison gives $+0.20$, $+0.14$, and $-0.03$, the last of which is a loss. Guidance
therefore moves the bulk of the sample rather than its best member, which is the
behaviour a population-level objective should produce and the reason the main table
reports the mean.

The seed spread is what makes the small-$k$ columns hard to use. Across the nine
rows it falls from $0.13$--$0.38$ kcal/mol at $k=1$ to $0.00$--$0.07$ at $k=100$,
so a $k=1$ gap of two tenths of a kcal/mol sits inside the noise while the same gap
at $k=100$ does not. Top-10 and Top-100 are also the order statistics the
synthesizable-design literature reports, which is
why the comparison in \S\ref{sec:main-results} rests on them. Synth. and Joint do not
vary with $k$ and are repeated here only so each row can be read on its own.

\begin{table}[t!]
\caption{Order statistics for every method of Table~\ref{tab:main}, mean $\pm$ sd
over three seeds, all rows at 100\% planner-label coverage. Every cell is computed
from the same generation pools and by the same script as Table~\ref{tab:main}, so
the Solve and Joint columns reproduce that table's Synth.\ and Hit columns exactly. Top-10 and Top-100
are the order statistics the synthesizable-design literature reports
\citep{gao2022sample}, and are stable enough across seeds to resolve
effects that the spread at $k \le 5$ hides. Top-$k$ in kcal/mol ($\downarrow$); \%$\leq\tau$, the share of a group's molecules at
or below its docking threshold and the docking term inside Hit, with Solve and Joint in \%
($\uparrow$).}
\label{tab:extk}
\begin{center}
\begin{small}
\setlength{\tabcolsep}{3.5pt}
\resizebox{\textwidth}{!}{%
\begin{tabular}{llrrrrrrr}
\toprule
\bf Target & \bf Method & \bf Top-1 & \bf Top-5 & \bf Top-10 & \bf Top-100 & \bf \%$\leq\tau$ & \bf Solve & \bf Joint \\
\hline \\[-1.8ex]
ACAA1 & GenMol & $-8.81${\tiny$\pm.29$} & $-8.50${\tiny$\pm.15$} & $-8.29${\tiny$\pm.11$} & $-7.53${\tiny$\pm.02$} & 34.2{\tiny$\pm$1.7} & 70.8{\tiny$\pm$0.6} & 20.9{\tiny$\pm$0.6} \\
 & TAGMol & $-10.49${\tiny$\pm.52$} & $-10.09${\tiny$\pm.35$} & $-9.89${\tiny$\pm.27$} & $-8.88${\tiny$\pm.02$} & 64.5{\tiny$\pm$0.6} & 4.0{\tiny$\pm$0.6} & 0.5{\tiny$\pm$0.5} \\
 & SAFE-GPT & $-9.45${\tiny$\pm.18$} & $-9.20${\tiny$\pm.18$} & $-8.99${\tiny$\pm.12$} & $-8.14${\tiny$\pm.05$} & 55.8{\tiny$\pm$0.7} & 57.8{\tiny$\pm$2.4} & 32.0{\tiny$\pm$2.0} \\
 & RxnFlow & $-10.17${\tiny$\pm.20$} & $-10.00${\tiny$\pm.13$} & $-9.82${\tiny$\pm.07$} & $-9.12${\tiny$\pm.04$} & $\mathbf{91.4}${\tiny$\pm$0.8} & 13.7{\tiny$\pm$2.0} & 11.8{\tiny$\pm$1.4} \\
 & ToolMol & $\mathbf{-10.89}${\tiny$\pm.37$} & $\mathbf{-10.64}${\tiny$\pm.35$} & $\mathbf{-10.30}${\tiny$\pm.32$} & $\mathbf{-9.21}${\tiny$\pm.25$} & 69.9{\tiny$\pm$3.5} & 27.6{\tiny$\pm$5.4} & 13.5{\tiny$\pm$2.6} \\
 & Ours ($\lambda_{\mathrm{syn}}{=}1$) & $-8.65${\tiny$\pm.32$} & $-8.21${\tiny$\pm.14$} & $-8.05${\tiny$\pm.12$} & $-7.37${\tiny$\pm.06$} & 28.7{\tiny$\pm$2.1} & $\mathbf{87.5}${\tiny$\pm$1.6} & 24.1{\tiny$\pm$1.4} \\
 & Ours ($\lambda_{\mathrm{syn}}{=}0.3$) & $-9.01${\tiny$\pm.21$} & $-8.65${\tiny$\pm.15$} & $-8.49${\tiny$\pm.15$} & $-7.90${\tiny$\pm.04$} & 70.2{\tiny$\pm$1.8} & 78.0{\tiny$\pm$0.7} & $\mathbf{52.2}${\tiny$\pm$1.9} \\
\midrule
c-MET & GenMol & $-9.85${\tiny$\pm.24$} & $-9.63${\tiny$\pm.23$} & $-9.39${\tiny$\pm.15$} & $-8.60${\tiny$\pm.05$} & 33.7{\tiny$\pm$0.4} & 70.7{\tiny$\pm$0.5} & 18.8{\tiny$\pm$0.4} \\
 & TAGMol & $-11.82${\tiny$\pm.24$} & $-11.50${\tiny$\pm.04$} & $-11.21${\tiny$\pm.04$} & $-10.21${\tiny$\pm.01$} & 64.7{\tiny$\pm$0.3} & 1.3{\tiny$\pm$0.1} & 0.2{\tiny$\pm$0.0} \\
 & SAFE-GPT & $-11.31${\tiny$\pm.38$} & $-10.90${\tiny$\pm.23$} & $-10.65${\tiny$\pm.14$} & $-9.62${\tiny$\pm.07$} & 62.3{\tiny$\pm$0.3} & 58.0{\tiny$\pm$2.2} & 36.8{\tiny$\pm$1.3} \\
 & RxnFlow & $-12.22${\tiny$\pm.22$} & $-11.98${\tiny$\pm.08$} & $-11.78${\tiny$\pm.06$} & $\mathbf{-10.95}${\tiny$\pm.02$} & $\mathbf{95.0}${\tiny$\pm$0.4} & 11.9{\tiny$\pm$0.4} & 10.8{\tiny$\pm$0.3} \\
 & ToolMol & $\mathbf{-12.96}${\tiny$\pm.27$} & $\mathbf{-12.50}${\tiny$\pm.24$} & $\mathbf{-12.24}${\tiny$\pm.24$} & $-10.88${\tiny$\pm.10$} & 69.1{\tiny$\pm$4.6} & 32.3{\tiny$\pm$2.4} & 18.6{\tiny$\pm$2.2} \\
 & Ours ($\lambda_{\mathrm{syn}}{=}1$) & $-9.68${\tiny$\pm.76$} & $-9.30${\tiny$\pm.26$} & $-9.11${\tiny$\pm.14$} & $-8.38${\tiny$\pm.02$} & 24.2{\tiny$\pm$2.2} & $\mathbf{87.9}${\tiny$\pm$1.5} & 20.9{\tiny$\pm$2.5} \\
 & Ours ($\lambda_{\mathrm{syn}}{=}0.3$) & $-9.99${\tiny$\pm.18$} & $-9.76${\tiny$\pm.06$} & $-9.58${\tiny$\pm.05$} & $-9.02${\tiny$\pm.04$} & 69.0{\tiny$\pm$1.3} & 72.7{\tiny$\pm$0.6} & $\mathbf{47.4}${\tiny$\pm$0.9} \\
\midrule
BRD4(2) & GenMol & $-10.50${\tiny$\pm.19$} & $-10.07${\tiny$\pm.19$} & $-9.88${\tiny$\pm.13$} & $-9.06${\tiny$\pm.04$} & 32.1{\tiny$\pm$1.5} & 70.7{\tiny$\pm$0.5} & 18.6{\tiny$\pm$1.1} \\
 & TAGMol & $-12.50${\tiny$\pm.25$} & $-11.64${\tiny$\pm.12$} & $-11.28${\tiny$\pm.06$} & $-9.50${\tiny$\pm.13$} & 14.6{\tiny$\pm$1.4} & 19.3{\tiny$\pm$0.4} & 0.1{\tiny$\pm$0.1} \\
 & SAFE-GPT & $-12.48${\tiny$\pm.35$} & $-11.83${\tiny$\pm.13$} & $-11.53${\tiny$\pm.12$} & $-10.49${\tiny$\pm.04$} & 67.3{\tiny$\pm$1.5} & 58.0{\tiny$\pm$2.2} & 40.4{\tiny$\pm$2.4} \\
 & RxnFlow & $-13.21${\tiny$\pm.14$} & $-12.71${\tiny$\pm.10$} & $-12.45${\tiny$\pm.09$} & $-11.44${\tiny$\pm.04$} & $\mathbf{93.1}${\tiny$\pm$0.6} & 17.9{\tiny$\pm$1.4} & 15.6{\tiny$\pm$1.9} \\
 & ToolMol & $\mathbf{-13.44}${\tiny$\pm.15$} & $\mathbf{-12.88}${\tiny$\pm.31$} & $\mathbf{-12.61}${\tiny$\pm.27$} & $\mathbf{-11.60}${\tiny$\pm.15$} & 71.7{\tiny$\pm$1.6} & 34.4{\tiny$\pm$7.1} & 19.0{\tiny$\pm$5.2} \\
 & Ours ($\lambda_{\mathrm{syn}}{=}1$) & $-10.25${\tiny$\pm.25$} & $-9.94${\tiny$\pm.10$} & $-9.76${\tiny$\pm.07$} & $-8.86${\tiny$\pm.04$} & 22.1{\tiny$\pm$0.2} & $\mathbf{87.9}${\tiny$\pm$1.5} & 19.3{\tiny$\pm$0.6} \\
 & Ours ($\lambda_{\mathrm{syn}}{=}0.3$) & $-10.47${\tiny$\pm.13$} & $-10.24${\tiny$\pm.03$} & $-10.11${\tiny$\pm.04$} & $-9.52${\tiny$\pm.00$} & 68.7{\tiny$\pm$2.7} & 70.4{\tiny$\pm$1.5} & $\mathbf{45.6}${\tiny$\pm$1.7} \\
\bottomrule
\end{tabular}}
% TODO: TargetDiff, MolCRAFT, RxnFlow rows.
\end{small}
\end{center}
\end{table}

\section{Autoguidance as a quality-only reference}
\label{app:autoguidance}
Autoguidance \citep{karras2024guiding} differs from every other mechanism in
Table~\ref{tab:mechanisms} in using no external predictor at all. It forms its
guidance direction from the difference between two generative models --- the
backbone $D_1$ and a deliberately degraded copy $D_0$ of it --- and extrapolates
away from the degraded one. Concretely, the two models' token logits are combined
at every sampling step as
\begin{equation}
  \ell_w = w\,\ell_1 + (1-w)\,\ell_0 = \ell_1 + (w-1)\,(\ell_1 - \ell_0),
  \label{eq:autoguidance}
\end{equation}
so that a weight $w>1$ moves the sampler \emph{away} from $D_0$ rather than toward
it; that displacement is what ``extrapolation'' means here. We use $w=1.5$.

``Degraded'' here is a capacity and training deficit, not a change of sampling
temperature. $D_0$ is trained on the same corpus with the same bracket-SAFE
tokenization as $D_1$, but has one ninth as many parameters and is trained for one
sixteenth as many steps; both deficits are applied together because the original
ablation finds either one alone markedly weaker. Matching the tokenization is a
requirement rather than a convenience, since Equation~\ref{eq:autoguidance} adds the
logits directly: a $D_0$ built from the default configuration has a $1{,}880$-token
vocabulary against $D_1$'s $1{,}882$, which makes the two tensors incomparable.
Sampling is otherwise identical to every other row of Table~\ref{tab:mechanisms} ---
the same confidence-based step count, softmax temperature $0.8$ and randomness $0.5$.

Autoguidance carries no synthesizability signal, so in
Table~\ref{tab:mechanisms} it should be read against the unguided backbone rather
than against the guided mechanisms: it tests whether better generation alone
improves routability, and so bounds how much of any mechanism's gain could be
explained without the planner. Its measured Solve rate is 65.1\%, below the
unguided value of 71.3\%. Two of its three seeds are at full planner-label coverage
and the third is at $90.2\%$, the only row of Table~\ref{tab:mechanisms} below full
coverage; crediting every unlabelled molecule as solved would raise
the mean by at most 3.3 points, which cannot reverse that ordering. This negative result shows that
planner guidance is not reproduced simply by extrapolating away from a smaller,
undertrained copy of the generator.

\section{Qualitative top-ranked molecules}
\label{app:top3}

\begin{figure}[p]
\centering\includegraphics[width=\linewidth,height=0.9\textheight,
  keepaspectratio]{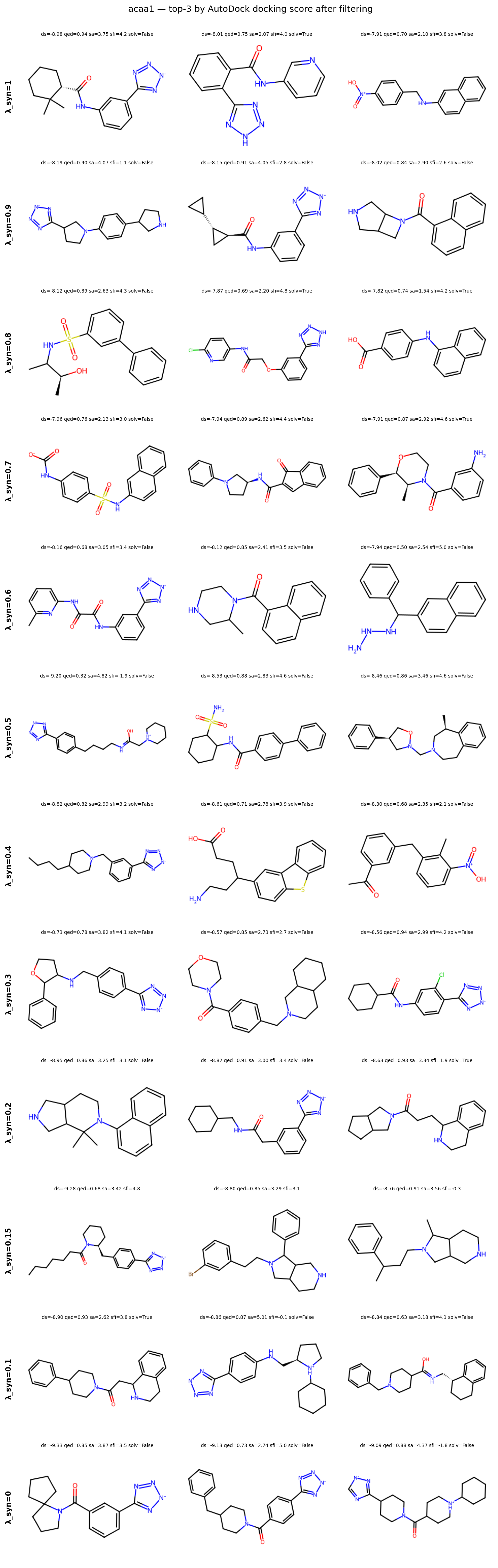}
\caption{Top-3 strongest binders per condition, ACAA1.}
\label{fig:tb-acaa1}
\end{figure}

\begin{figure}[p]
\centering\includegraphics[width=\linewidth,height=0.9\textheight,
  keepaspectratio]{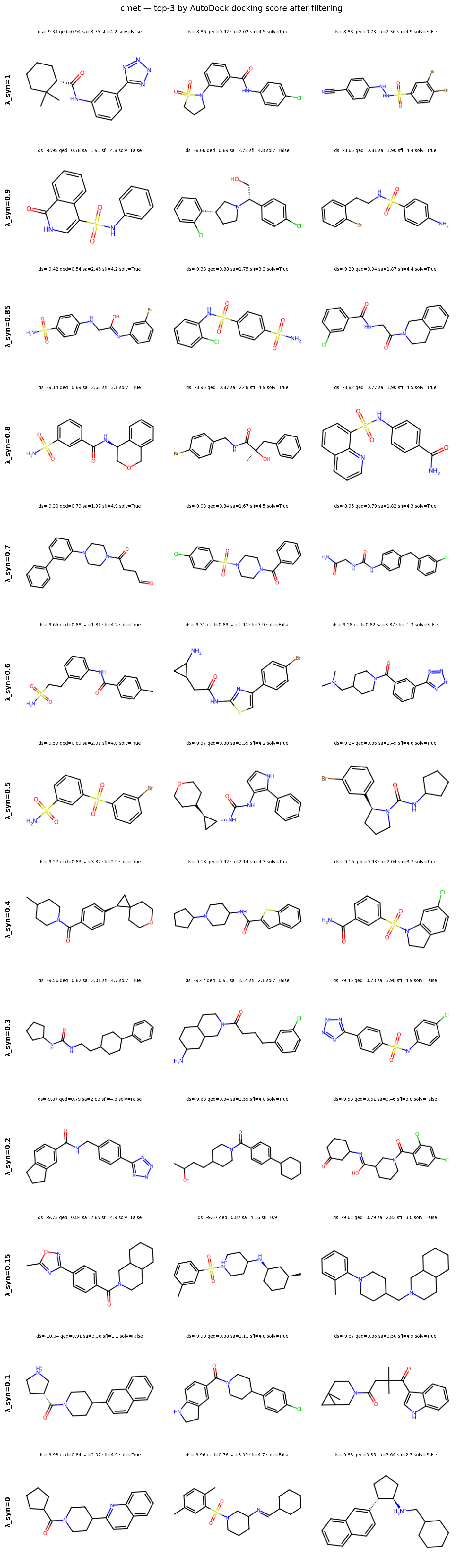}
\caption{Top-3 strongest binders per condition, c-MET.}
\label{fig:tb-cmet}
\end{figure}

\begin{figure}[p]
\centering\includegraphics[width=\linewidth,height=0.9\textheight,
  keepaspectratio]{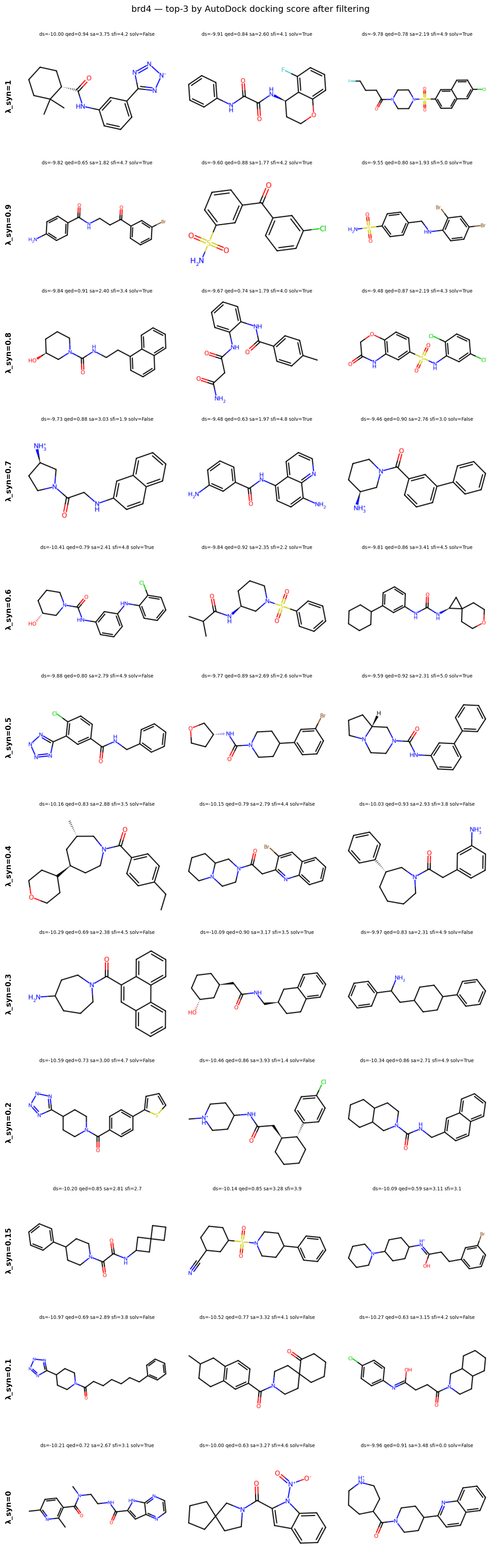}
\caption{Top-3 strongest binders per condition, BRD4(2).}
\label{fig:tb-brd4}
\end{figure}

\begin{figure}[p]
\centering\includegraphics[width=\linewidth,height=0.9\textheight,
  keepaspectratio]{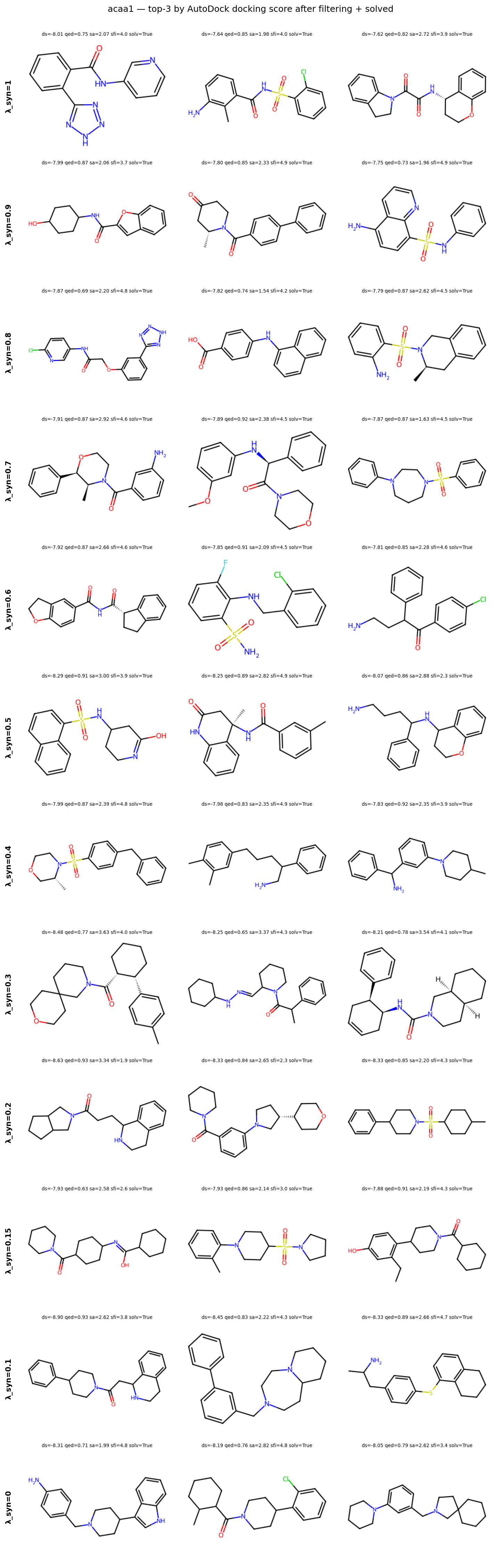}
\caption{Top-3 binders with a measured AiZynthFinder route, ACAA1.}
\label{fig:ts-acaa1}
\end{figure}

\begin{figure}[p]
\centering\includegraphics[width=\linewidth,height=0.9\textheight,
  keepaspectratio]{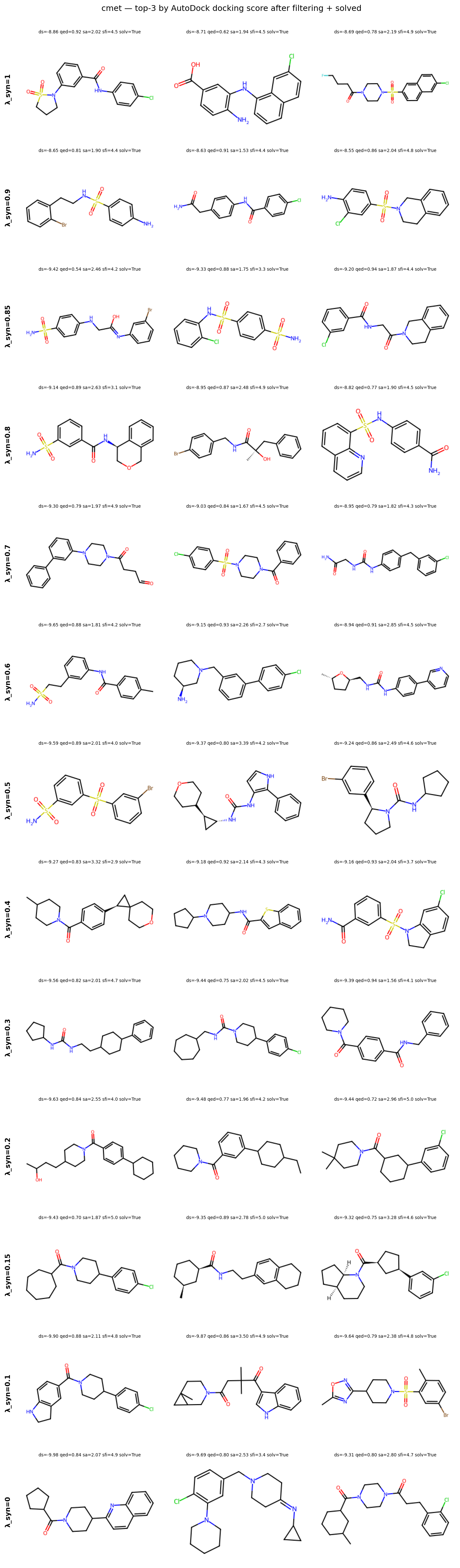}
\caption{Top-3 binders with a measured AiZynthFinder route, c-MET.}
\label{fig:ts-cmet}
\end{figure}

\begin{figure}[p]
\centering\includegraphics[width=\linewidth,height=0.9\textheight,
  keepaspectratio]{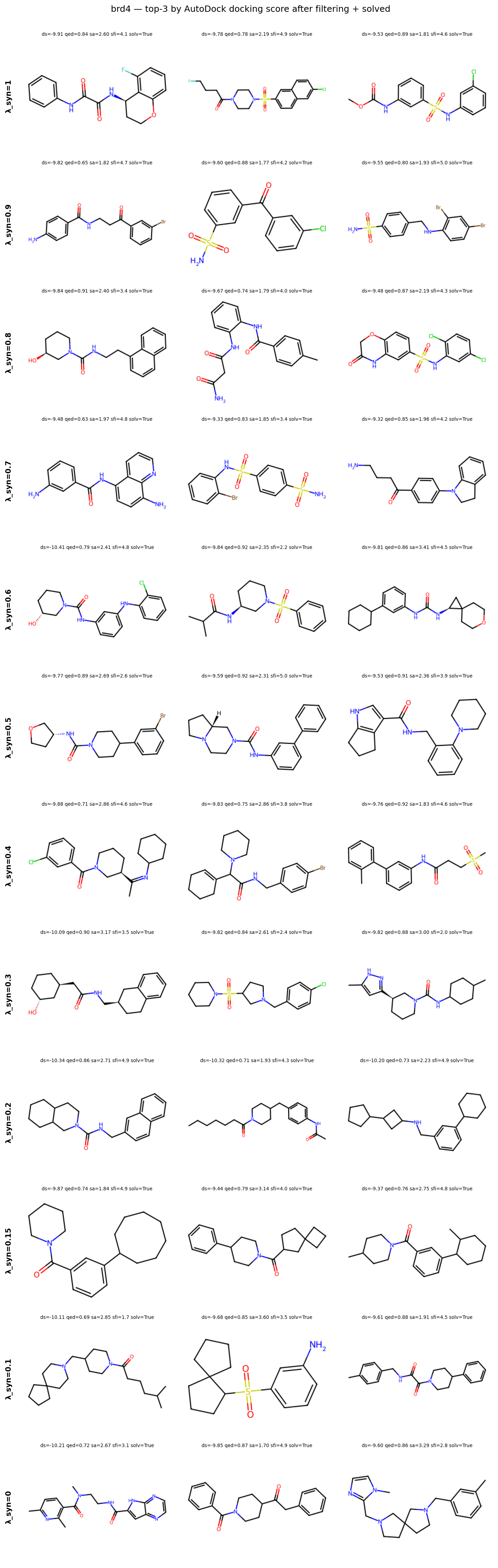}
\caption{Top-3 binders with a measured AiZynthFinder route, BRD4(2).}
\label{fig:ts-brd4}
\end{figure}

For each target and synthesis weight $\lambda_{\mathrm{syn}}$, we pool the
generations from three seeds and de-duplicate on canonical SMILES
($\sim\!2{,}600$ molecules per cell), then apply a six-stage cascade in which
each stage targets a distinct failure mode of the generative model. We first
remove structural liabilities with three complementary medicinal-chemistry
filters: REOS~\citep{walters2002prediction} to reject reactive
and PAINS-like substructures (Glaxo rule set); a RingSystemLookup screen
against a ChEMBL-derived reference to discard molecules containing
unprecedented ring topologies; and MolSkill~\citep{choung2023extracting}, a
learned medicinal-chemistry preference model, thresholded at the $90$th
percentile of the training distribution so that $90\%$ of reference drugs are
retained by construction. We then impose two physicochemical constraints
motivated by the oversized, lipophilic outliers observed among the raw
top-ranked molecules: a longest-aliphatic-chain length $\le 7$ to suppress long
greasy tails, and a Solubility Forecast Index~\citep{hill2010getting},
$\mathrm{SFI} = \mathrm{clogD}_{7.4} + N_{\mathrm{aromatic\ rings}} < 5$, where
$\mathrm{clogD}_{7.4}$ is predicted by a LightGBM model trained on ChEMBL, to
enforce a favorable solubility profile. Finally, we require ground-truth
synthetic accessibility: a molecule must admit a full retrosynthetic route to
purchasable ZINC building blocks under AiZynthFinder
within a budget of $500$ MCTS iterations (USPTO $+$ RingBreaker expansion
policies, USPTO filter; the $\mathrm{solved}_{B500}$ criterion). Molecules
passing all six stages constitute the filtered pool, from which we select the
top-$3$ representatives by AutoDock docking score for display; this yields
chemically sensible, soluble, and synthesizable exemplars in place of the raw
docking-ranked top-$3$. Figures~\ref{fig:tb-acaa1}--\ref{fig:ts-brd4} visualize the results.

The final stage of that cascade is necessary for the molecules shown here but it is
not sufficient for laboratory synthesis, and the cascade does not close the gap. As
Section~\ref{sec:experiments} states, a positive $\mathrm{solved}_{B500}$ verdict
certifies only that a route to purchasable building blocks exists under one planner
configuration and one search budget. It carries no information about yield,
operational complexity, protecting-group strategy, or whether the proposed
disconnections are selective on the actual substrate. AiZynthFinder's USPTO filter
constrains the plausibility of each individual reaction, but it does not evaluate
stereochemical or strain feasibility, which is where a planner verdict and a bench
outcome diverge most often. The figures below should therefore be read as exemplars
that survive a computational screen, not as compounds we claim are ready to make.

Structural statistics make the same point from the other direction, and they show
what a solve rate on its own does not. On the c-MET pool, $42.3\%$ of RxnFlow's
molecules contain a three-membered ring against $2.4\%$ of SynGuide's at
$\lambda_{\mathrm{syn}}{=}0.3$, and $42.8\%$ of TAGMol's contain a ring of size
eight or larger against $2.6\%$ of SynGuide's. Neither feature is forbidden, and the
planner label scores them only indirectly, through whether a route happens to be
found; both are nonetheless strong indicators of practical difficulty. A method can
therefore be favored or penalized by the $B{=}500$ criterion for reasons only loosely
related to how hard its molecules are to make, which is the main reason we report the
planner-free measures alongside it.

\section{Closest prior art, by axis}
\label{app:priorart}
Table~\ref{tab:priorart} separates our contribution from the two pieces of prior art that
are nearest to it. The label definition and the predictor input are the two axes on which
all three differ.

\begin{table}[htb!]
\caption{The closest prior art, by axis. RAscore learns a planner surrogate but is applied
after generation; SYNC guides a generative model with a learned synthesizability classifier,
in a continuous-coordinate state space. A dash marks an axis the method does not address.}
\label{tab:priorart}
\begin{center}
\begin{small}
\setlength{\tabcolsep}{4pt}
\begin{tabular}{p{0.13\linewidth}p{0.21\linewidth}p{0.24\linewidth}p{0.30\linewidth}}
\toprule
\bf Axis & \bf RAscore \citep{thakkar2021retrosynthetic} & \bf SYNC \citep{liu2026sync} &
\bf SynGuide \\
\midrule
Label & planner surrogate, binary & learned 3D synthesizability classifier &
planner surrogate at a \textbf{fixed, declared search budget} \\
Used as & post-hoc filter & guidance, with a preference-optimization stage &
\textbf{guidance only}, frozen backbone, no planner call at sampling time \\
Generator & --- & continuous-coordinate 3D diffusion &
\textbf{masked discrete diffusion} over SAFE tokens \\
Predictor input & clean molecule & clean molecule &
\textbf{partially masked sequences} (AUROC $0.726$ at $80\%$ masking,
Appendix~\ref{app:predictor}) \\
Multi-objective & --- & --- &
\textbf{RMS-normalized two-term guidance}, so $\lambda$ denotes a comparable trade-off \\
\bottomrule
\end{tabular}
\end{small}
\end{center}
\end{table}

\section{Novelty and distributional statistics}
\label{app:novelty}
A predictor-guided sampler could raise its measured solve rate by drifting back toward the
molecules its predictor was supervised on, which would make the gain an artifact of the
supervision rather than a property of the mechanism. Table~\ref{tab:novelty} tests this
directly, comparing each condition's c-MET generations with the $9{,}752$-molecule
supervision pool of the RA predictor using Morgan fingerprints of radius $2$. The three
seeds are pooled and deduplicated on canonical SMILES here, so the counts differ slightly
from Table~\ref{tab:main}, which deduplicates within each seed.

\begin{table}[htb!]
\caption{Similarity of the generated molecules to the RA predictor's supervision pool
($n=9{,}752$), on c-MET. ``In pool'' is the fraction of generations whose canonical SMILES
appears in the pool; the remaining columns summarize each molecule's maximum Tanimoto
similarity to the pool. Lower is more novel.}
\label{tab:novelty}
\begin{center}
\begin{small}
\begin{tabular}{lrrrrr}
\toprule
\bf Condition & \bf $n$ & \bf In pool (\%) & \bf Mean max sim. & \bf $\geq 0.4$ (\%) &
\bf $\geq 0.6$ (\%) \\
\midrule
Unguided                                    & $2{,}693$ & $78.7$ & $0.908$ & $98.1$ & $86.0$ \\
SynGuide ($\lambda_{\mathrm{syn}}{=}1$)     & $2{,}638$ & $7.4$  & $0.515$ & $77.6$ & $20.3$ \\
SynGuide ($\lambda_{\mathrm{syn}}{=}0.3$)   & $2{,}533$ & $1.7$  & $0.543$ & $88.0$ & $27.8$ \\
\bottomrule
\end{tabular}
\end{small}
\end{center}
\end{table}

Guidance moves samples away from the supervision pool rather than toward it. Mean maximum
similarity falls from $0.908$ to $0.515$ at $\lambda_{\mathrm{syn}}{=}1$ while the solve rate
rises from $70.7\%$ to $87.8\%$, and the fraction of generations found exactly in the pool
falls from $78.7\%$ to $7.4\%$. The first row is expected by construction and is not a
finding: the supervision pool was itself sampled from the unguided backbone, so an unguided
pool overlaps it heavily by definition. The two guided rows are what carry the argument.

Table~\ref{tab:distshift} reports how the generated distribution itself moves, under the
deduplication convention of Table~\ref{tab:main}. Combined guidance yields slightly heavier
molecules with more rings, and raises the incidence of two ring features that complicate
synthesis without being penalized by the planner label: rings of size eight or larger
($0.7\%$ to $2.6\%$) and three-membered rings ($1.8\%$ to $2.4\%$). The RA-only setting
shifts the distribution much further, and not in a direction we would defend: atom
stereocenters fall from $0.54$ to $0.17$ per molecule and the fraction of sp$^3$ carbon from
$0.47$ to $0.09$, so its molecules are substantially flatter and more often achiral. Since
AiZynthFinder's USPTO filter constrains reaction plausibility but not stereochemical
feasibility, part of the solve rate at $\lambda_{\mathrm{syn}}{=}1$ is bought by generating
the kind of chemistry the planner finds easiest to route. This is one reason we take
$\lambda_{\mathrm{syn}}{=}0.3$ rather than $\lambda_{\mathrm{syn}}{=}1$ as the operating
point.

\begin{table}[htb!]
\caption{Distributional statistics on c-MET, deduplicated within each seed as in
Table~\ref{tab:main}. fsp$^3$ is the fraction of sp$^3$-hybridized carbon; the last two
columns are the percentage of molecules containing a ring of size $\geq 8$ and a
three-membered ring.}
\label{tab:distshift}
\begin{center}
\begin{small}
\begin{tabular}{lrrrrrr}
\toprule
\bf Condition & \bf MW & \bf Rings & \bf Stereocenters & \bf fsp$^3$ &
\bf Ring $\geq 8$ (\%) & \bf 3-ring (\%) \\
\midrule
Unguided                                    & $277$ & $2.29$ & $0.54$ & $0.47$ & $0.7$ & $1.8$ \\
SynGuide ($\lambda_{\mathrm{syn}}{=}1$)     & $266$ & $2.37$ & $0.17$ & $0.09$ & $0.3$ & $1.0$ \\
SynGuide ($\lambda_{\mathrm{syn}}{=}0.3$)   & $288$ & $2.62$ & $0.52$ & $0.38$ & $2.6$ & $2.4$ \\
\bottomrule
\end{tabular}
\end{small}
\end{center}
\end{table}

\section{Four other accessibility measures}
\label{app:panel}
A single planner's verdict could reflect that planner's idiosyncrasies. This appendix scores
the same c-MET molecule pools with four further measures and reports where they agree with
the $B{=}500$ label and where they do not. Their independence from our supervision signal
differs, and the comparison is misleading without that qualification. SAscore
\citep{ertl2009estimation} is a fragment-contribution score and SYBA
\citep{vorvsilak2020syba} a fragment Bayesian classifier; neither uses a planner, a template
library or a building-block stock. SCscore \citep{coley2018scscore} is trained on Reaxys
reaction counts. RAscore \citep{thakkar2021retrosynthetic}, by contrast, is trained on
AiZynthFinder output, so its agreement with our label partly reflects shared supervision
rather than independent corroboration.

\begin{table}[htb!]
\caption{Four accessibility measures on the c-MET pools, alongside the AiZynthFinder solve
rate from Table~\ref{tab:main}. SYBA is reported as the fraction of molecules its classifier
calls easy-to-synthesize (ES), which its own documentation recommends over the raw score.}
\label{tab:panel}
\begin{center}
\begin{small}
\setlength{\tabcolsep}{4pt}
\resizebox{\textwidth}{!}{%
\begin{tabular}{lrrrrrrr}
\toprule
\bf Method & \bf $n$ & \bf SAscore ($\downarrow$) & \bf \%SA$\leq$4 ($\uparrow$) &
\bf SCscore ($\downarrow$) & \bf RAscore ($\uparrow$) & \bf \%SYBA ES ($\uparrow$) &
\bf MW \\
\midrule
SynGuide ($\lambda_{\mathrm{syn}}{=}1$)   & $2{,}730$ & $\mathbf{1.98}$ & $\mathbf{99.8}$ & $\mathbf{2.58}$ & $\mathbf{0.979}$ & $98.6$ & $266$ \\
SynGuide ($\lambda_{\mathrm{syn}}{=}0.3$) & $2{,}607$ & $2.32$ & $98.9$ & $3.01$ & $0.941$ & $97.3$ & $288$ \\
GenMol (unguided)                         & $2{,}776$ & $2.45$ & $94.1$ & $2.95$ & $0.971$ & $98.4$ & $277$ \\
ToolMol                                   & $3{,}000$ & $3.01$ & $93.3$ & $4.11$ & $0.882$ & $\mathbf{99.0}$ & $426$ \\
SAFE-GPT                                  & $2{,}796$ & $3.44$ & $75.6$ & $3.76$ & $0.886$ & $97.5$ & $358$ \\
RxnFlow                                   & $2{,}840$ & $4.37$ & $32.8$ & $4.40$ & $0.472$ & $50.1$ & $427$ \\
TAGMol                                    & $3{,}000$ & $5.40$ & $10.5$ & $4.20$ & $0.249$ & $6.9$ & $371$ \\
\bottomrule
\end{tabular}}
\end{small}
\end{center}
\end{table}

At $\lambda_{\mathrm{syn}}{=}1$ the pool is first of the seven on SAscore, SCscore and
RAscore and second on \%SYBA ES, while also being the lightest at $266$ Da, so the result is
not bought with molecular size. At $\lambda_{\mathrm{syn}}{=}0.3$ the surrogates do
\emph{not} consistently favour SynGuide over its own backbone: SAscore improves
($2.32$ against $2.45$) while SCscore, RAscore and \%SYBA ES are marginally worse. The
pattern tracks effect size rather than method quality. On c-MET the planner moves the solve
rate from $70.7\%$ to $87.9\%$ at $\lambda_{\mathrm{syn}}{=}1$, a gap all four surrogates
register, but only from $70.7\%$ to $72.7\%$ at $\lambda_{\mathrm{syn}}{=}0.3$, which they
cannot resolve, since every backbone-derived pool already sits at $94$--$99\%$ SYBA ES.

Because guidance also shifts molecular weight, Table~\ref{tab:mwmatched} repeats the
within-backbone comparison inside shared $20$ Da bins, weighting each bin equally.
Matched this way, $\lambda_{\mathrm{syn}}{=}1$ improves on the backbone under all four
measures, while $\lambda_{\mathrm{syn}}{=}0.3$ does so only under SAscore.

\begin{table}[htb!]
\caption{Within-backbone comparison matched on molecular weight: $16$ shared $20$ Da bins
present in all three arms with at least $60$ molecules each, $n=7{,}923$, every bin weighted
equally.}
\label{tab:mwmatched}
\begin{center}
\begin{small}
\begin{tabular}{lrrr}
\toprule
\bf Measure & \bf GenMol (unguided) & \bf $\lambda_{\mathrm{syn}}{=}0.3$ &
\bf $\lambda_{\mathrm{syn}}{=}1$ \\
\midrule
SAscore ($\downarrow$)   & $2.276$ & $2.152$ & $\mathbf{1.913}$ \\
SCscore ($\downarrow$)   & $2.589$ & $2.607$ & $\mathbf{2.315}$ \\
RAscore ($\uparrow$)     & $0.974$ & $0.954$ & $\mathbf{0.982}$ \\
\%SYBA ES ($\uparrow$)   & $96.0$  & $93.8$  & $\mathbf{97.2}$ \\
\midrule
mean MW                  & $269.0$ & $287.0$ & $266.7$ \\
\bottomrule
\end{tabular}
\end{small}
\end{center}
\end{table}

Finally, we ask how well each measure predicts the $B{=}500$ label itself, over the
$13{,}389$ molecules carrying both ($58.9\%$ solved): AUROC $0.894$ for SAscore, $0.828$ for
RAscore, $0.757$ for SYBA and $0.755$ for SCscore. The ordering is worth noting, because it
runs against the hypothesis that our label exploits one planner's quirks: the
\emph{planner-free} SAscore predicts the AiZynthFinder outcome better than RAscore, which was
trained on AiZynthFinder output.

\section{Design-choice ablations}
\label{app:design}
Each row of Table~\ref{tab:design} changes one factor of the guidance rule and leaves the
rest of the configuration at the operating point ($\lambda_{\mathrm{syn}}=0.3$, $\gamma=2$,
$s=0.028$). All arms are paired over the same nine (target, seed) groups at $100\%$
planner-label coverage, so Solve and Joint are comparable with Table~\ref{tab:main}, whose
$\lambda_{\mathrm{syn}}{=}0.3$ row averages to the same $73.7\%$ Solve across the three
targets.

\begin{table}[htb!]
\caption{Single-factor changes to the guidance rule, mean $\pm$ sd over nine (target, seed)
groups. ``Prob.\ shift'' is the mean per-step change in the sampler's token distribution
caused by the guidance term. The unguided backbone is a reference, not an arm.}
\label{tab:design}
\begin{center}
\begin{small}
\begin{tabular}{lrrrrr}
\toprule
\bf Arm & \bf Solve (\%) & \bf Joint (\%) & \bf Mean dock & \bf \%$\leq\tau$ &
\bf Prob.\ shift \\
\midrule
Main rule ($\hat{x}_0$, RMS-normalized) & $73.68${\scriptsize$\pm3.48$} & $48.40${\scriptsize$\pm3.26$} & $-7.49$ & $69.3$ & $0.260$ \\
No gradient normalization               & $71.26${\scriptsize$\pm0.41$} & $19.97${\scriptsize$\pm1.62$} & $-6.93$ & $33.6$ & $0.0014$ \\
Hard argmax instead of soft $\hat{x}_0$ & $79.36${\scriptsize$\pm3.60$} & $38.61${\scriptsize$\pm1.55$} & $-7.30$ & $49.7$ & $0.254$ \\
\midrule
\emph{(reference)} unguided backbone    & $70.73$ & $19.43$ & $-6.93$ & $33.3$ & --- \\
\bottomrule
\end{tabular}
\end{small}
\end{center}
\end{table}

The two arms fail in different ways, and the probability-shift column is what separates them.

\paragraph{Normalization determines whether guidance acts at all.} Removing it collapses the
per-step probability shift by a factor of $186$ ($0.260$ to $0.0014$) and leaves a sampler
that is statistically indistinguishable from the unguided backbone on the docking channel:
mean docking $-6.93$ against $-6.93$ (paired $p=0.388$) and $\%\leq\tau$ of $33.6$ against
$33.3$ ($p=0.444$), with Solve rising by only $0.5$ points. Joint falls by $28.43$ points
($p<10^{-9}$, worse in $9$ of $9$ groups). This is not a reweighting of the two objectives;
the guidance term becomes numerically inert.

\paragraph{One part of that is tunable and one part is not.} The raw gradients have RMS
between $2$ and $5\times10^{-3}$, so at the tuned $(\gamma,s)$ the perturbation added to
logits of order $1$ to $10$ is $1.7$ to $2.2\times10^{-4}$, smaller than the normalized
$0.056$ by a factor of $250$ to $330$. That part could be recovered by raising the guidance
scale. What no single global scale can repair is that the two objectives' raw gradient
magnitudes differ by a \emph{target-dependent} factor --- the ratio of synthesizability to
docking gradient RMS is $2.45$ on ACAA1, $2.40$ on BRD4(2) and $1.49$ on c-MET --- so a
nominal $\lambda_{\mathrm{syn}}=0.3$ acts as an effective $0.512$, $0.507$ and $0.389$ on the
three targets, a spread of $0.123$, against $0.300$ everywhere once the gradients are
normalized. Normalization is therefore what makes $\lambda_{\mathrm{syn}}$ mean the same
thing across targets.

\paragraph{The soft relaxation sets the direction of guidance, not its strength.} Replacing
$\hat{x}_0$ with a straight-through one-hot argmax leaves the probability shift essentially
unchanged ($0.254$ against $0.260$) but reallocates it: Solve rises by $5.68$ points
($p<10^{-5}$, better in $9$ of $9$) while $\%\leq\tau$ falls from $69.3$ to $49.7$ and Joint
by $9.80$ points ($p<10^{-4}$, worse in $9$ of $9$). Discarding the softmax Jacobian keeps
each term at unit RMS after renormalization but points it elsewhere. The arm also leaves the
region the label pool covers: $82.6\%$ of its molecules fall outside that pool, against
$8.4\%$ for the no-normalization arm at the same weight and seeds.

\paragraph{The predictor's training distribution matters; its query time does not.} Two
further single-factor contrasts, paired over the same nine groups: training the predictor on
noised inputs rather than clean molecules only is worth $+2.31$ points of Solve
($p=0.009$, better in $8$ of $9$ groups), but it costs $0.016$ on the docking hit fraction
($p=0.045$) and leaves Joint unchanged ($+0.44$ points, $p=0.52$), so it is load-bearing for
synthesizability specifically rather than for the joint objective. Querying the predictor at
$t=1$ instead of the current diffusion time is a measured null: Solve $-0.21$ points
($p=0.84$, $4$ of $9$), Joint $+1.06$ points ($p=0.34$). The simplification of
Appendix~\ref{app:guidance} therefore costs nothing, and we do not claim it saves anything
either, since the two modes are the same computation graph.

\paragraph{Guidance against the same surrogate used as a filter.} A learned
synthesizability surrogate can also be applied after generation, which is how RAscore
\citep{thakkar2021retrosynthetic} is normally used. We ran that comparison on the same pools,
ranking each unfiltered pool by the RA predictor and keeping the top fraction.
Table~\ref{tab:filter} reports both quantities that matter: purity, the hit rate among the
molecules kept, and yield, the number of hits per $100$ molecules generated and docked.

\begin{table}[htb!]
\caption{Guidance compared with the same predictor used as a post-hoc filter. Purity is the
hit rate among kept molecules; yield is $\text{keep}\times\text{purity}$, the hits per $100$
molecules generated and docked. At $\text{keep}=1$ the two coincide. Label coverage is $100\%$
except for one cell at $99.4\%$.}
\label{tab:filter}
\begin{center}
\begin{small}
\begin{tabular}{llrrrrrr}
\toprule
& & \multicolumn{3}{c}{\bf Purity (\%)} & \multicolumn{3}{c}{\bf Yield per 100} \\
\cmidrule(lr){3-5} \cmidrule(lr){6-8}
\bf Pool & \bf keep & \bf ACAA1 & \bf BRD4(2) & \bf c-MET & \bf ACAA1 & \bf BRD4(2) & \bf c-MET \\
\midrule
Unguided                                       & $1.00$ & $20.9$ & $18.5$ & $18.7$ & $20.9$ & $18.5$ & $18.7$ \\
Unguided, RA-filtered                          & $0.25$ & $22.8$ & $24.2$ & $27.1$ & $5.7$  & $6.0$  & $6.8$ \\
Docking-only ($\lambda_{\mathrm{syn}}{=}0$)    & $1.00$ & $39.4$ & $23.2$ & $25.5$ & $39.4$ & $23.2$ & $25.5$ \\
Docking-only, RA-filtered                      & $0.25$ & $53.4$ & $53.0$ & $51.0$ & $13.4$ & $13.3$ & $12.8$ \\
\midrule
\bf SynGuide ($\lambda_{\mathrm{syn}}{=}0.3$)  & $1.00$ & $\mathbf{52.2}$ & $\mathbf{45.6}$ & $\mathbf{47.4}$ & $\mathbf{52.2}$ & $\mathbf{45.6}$ & $\mathbf{47.4}$ \\
\bottomrule
\end{tabular}
\end{small}
\end{center}
\end{table}

The filter does what a filter can do: on the docking-only pool it raises purity from $39.4$,
$23.2$ and $25.5$ to $53.4$, $53.0$ and $51.0$. At $\text{keep}=0.25$ that purity
\emph{matches} ours ($53.7$, $53.2$ and $51.7$) on all three targets, and we state that
plainly rather than leave it to be found. What the filter cannot do is raise yield, because
yield is $\text{keep}\times\text{purity}$: matching our unfiltered yield while keeping a
quarter of the samples would require a purity above $100\%$ --- $209\%$, $182\%$ and $190\%$
on the three targets. The filtered arm reaches our purity by generating and docking about four
times as many molecules, since it discards three of every four. A surrogate applied after
generation can only select among the molecules the backbone already proposed; applied as
guidance, it changes which molecules are proposed.

\end{document}